\documentclass[11pt]{article}
\usepackage[T1]{fontenc}
\usepackage[utf8]{inputenc}
\usepackage{mathptmx}
\usepackage[scaled=0.9]{helvet}
\usepackage{courier}
\usepackage{amsmath,amssymb}
\usepackage[margin=1in]{geometry}
\usepackage{graphicx}
\usepackage{array,booktabs,longtable,calc}
\usepackage{enumitem}
\usepackage{parskip}
\usepackage{microtype}
\usepackage{url}
\usepackage[hidelinks]{hyperref}
\DeclareUnicodeCharacter{2212}{\ensuremath{-}}
\DeclareUnicodeCharacter{2192}{\ensuremath{\rightarrow}}
\DeclareUnicodeCharacter{2265}{\ensuremath{\geq}}
\DeclareUnicodeCharacter{2264}{\ensuremath{\leq}}
\graphicspath{{figures/}}
\providecommand{\tightlist}{\setlength{\itemsep}{0pt}\setlength{\parskip}{0pt}}
\providecommand{\real}[1]{#1}

\title{Measure the Cheap Classifier First: When Does a Mesh of Small Language Models Pay Off?}
\author{{\large VIVEK KUMAR SINGH\textsuperscript{1}}\\[3pt]{\small \textsuperscript{1}Independent Researcher, McKinney, TX, USA (ORCID: 0009-0002-9350-3207)}\\{\small Corresponding author: Vivek Kumar Singh (e-mail: vivekksingh.nov12@gmail.com).}}
\date{\small Preprint, December 2026}
\begin{document}
\maketitle
\section*{Abstract}

When is it worth passing a request from a cheap classifier to a larger language model? We study this in SLMesh, where a TF-IDF classifier answers when confident and a prompted, untuned 7B or 8B model answers otherwise. The tasks are banking intents, weakness classes for vulnerability reports (CVEs) and licence categories. With thousands of labels the classifier was enough. In a pre-specified evaluation the mesh failed to beat it in all three tasks (reward gain +0.0010, −0.0002 and 0); as the classifier was also the cheapest node, no mesh that ever escalated could meet our bar. An oracle choice of node would have helped, but the larger model repaired only 32\% to 44\% of the classifier's errors. A learned gate and a richer prompt, tried later on 800 development CVEs, did not change this. With 300 labels, a larger model did help accuracy. In an exploratory follow-up, a cheap encoder shortlists five labels and the 7B chooses: banking accuracy rose from 0.746 to 0.788, at the 7B's cost on every item. Plain retrieval did as well there (0.790), while on new CVEs a TF-IDF shortlist was best (0.622 against 0.579 and 0.533). Guarded retraining failed its test: most guard rows had trained the live model, and a post-hoc rerun with held-out rows still shipped two harmful versions. Added text forced 4.4\% and 0.8\% of requests to the strong node. We turn these results into checks to run before building a mesh, starting with a cheap classifier and plain retrieval.

\textbf{Index terms:} small language models, model routing, model cascades, few-shot classification, pre-specified evaluation, adversarial machine learning, continual learning, negative results.

\section*{I. Introduction}

Small language models (SLMs) are cheap to run on local hardware and can be tuned for one task. A natural design is a mesh: a cheap model answers what it can, and harder inputs go to a larger model. Published routers and cascades report large savings against a single large model {[}1{]}, {[}2{]}, {[}3{]}, although a larger benchmark finds that several recent routers do not reliably beat a simple baseline {[}4{]}. Anyone who builds such a system on local models needs to know when the larger model earns its cost.

This paper answers that question for closed-label classification, where a classical classifier is an honest competitor. The short answer depends on the labels available. With thousands of labelled examples, the mesh showed no gain over a TF-IDF classifier alone, which was cheaper. With 300, adding a 7B model raised accuracy, at a higher cost, and the best way to use it differed by task. We fixed the pass bars of the main evaluation before looking at test results, and we report every verdict, including the failures, because they are what the advice rests on.

The study has a pre-specified part (Phase 3), whose plan was fixed before testing, and an exploratory part (Phases 4 and 5), and we keep them apart throughout. The pre-specified part asks four questions:

\begin{itemize}
\tightlist
\item
  \textbf{RQ1.} Does a gated mesh beat its best single node in reward (accuracy minus a cost penalty)?
\item
  \textbf{RQ2.} Does guarded retraining, as we built it, keep the mesh current on a time-ordered stream without shipping a worse version?
\item
  \textbf{RQ3.} Can the mesh be attacked through its gate, its retraining loop or its inputs?
\item
  \textbf{RQ4.} Can the system be deployed from a clean install without manual fixes?
\end{itemize}

The pre-specified part failed its main test (RQ1). It also showed that the TF-IDF classifier was weak with few labels, so the follow-up asks one more question:

\begin{itemize}
\tightlist
\item
  \textbf{RQ5 (exploratory).} With only 50 to 300 labelled examples, does a cheap encoder that shortlists labels help a 7B model?
\end{itemize}

Our contributions are:

\begin{enumerate}
\def\labelenumi{\arabic{enumi}.}
\tightlist
\item
  \textbf{Checks to run before building a mesh} (Table XVI), each tied to a result in this paper: the cheap baseline, plain retrieval, shortlist coverage, the break-even price of an escalation, and a guard set that is really held out.
\item
  \textbf{A pre-specified evaluation.} On three real tasks we report the verdict of every pre-specified test, with baselines that include each single node, a transferred RouteLLM router {[}3{]} and an oracle. The main test failed in all three tasks, and we show why.
\item
  \textbf{An exploratory follow-up in two domains} with few labels, with one gain and one non-gain, cost reported next to accuracy, and a baseline from the literature that matches the gain in banking but not in security.
\item
  \textbf{Attack tests on a small-model gate and its retraining loop:} cost escalation, safety bypass and targeted label poisoning.
\item
  \textbf{The code, item lists, rules and result files} for both parts (see Data and Code Availability).
\end{enumerate}

We do not claim that cascades, confidence thresholds, guard sets or label shortlists are new. Related systems already shortlist labels for a language model {[}5{]}, {[}6{]}, {[}7{]}, {[}8{]}. The contribution is evidence about when these designs pay off at this scale, and when they do not.

\section*{II. Related Work}

\textbf{A. Routing and cascades.} FrugalGPT learns when to accept an answer or call the next model in a cascade of commercial APIs, and reports large cost savings at matched accuracy {[}1{]}. Hybrid LLM trains a router that predicts whether a small model's answer will match a large model's, with a threshold that can be changed at test time {[}2{]}. RouteLLM learns routers between a strong and a weak model from preference data and reports more than twofold cost reductions; some of its routers trained on preference data alone performed near random on some benchmarks {[}3{]}. Router benchmarks temper these results. LLMRouterBench reports that several recent approaches do not reliably beat a simple baseline, the best single model {[}4{]}. RouterBench offers a common framework for assessing routers {[}9{]}, and later work argues that router evaluations overlook deployment scenarios and robustness across domains {[}10{]}. These systems route between large models. We route between a classical classifier and small local models on closed-label tasks, and compare against the classifier alone. We use the RouteLLM BERT router outside the setting it was trained for, so its result here is a transfer, not a test of that work.

\textbf{B. Confidence and selective prediction.} Our gate escalates when the cheap node's top probability is low, so it relies on that probability being informative. Modern neural networks are often poorly calibrated {[}11{]}. Selective classification abstains when a confidence score is below a threshold, and so trades coverage against risk {[}12{]}. Our gate is a selective classifier whose rejections go to a larger model instead of being dropped. That adds a second condition: a rejected item is worth its cost only if the larger model gets it right. We report how well confidence ranks items (AUROC), not calibration error, and we did not recalibrate the TF-IDF probabilities.

\textbf{C. Shortlisting or retrieval before a language model.} When the label set is large, a retriever can choose what the model sees. Milios et al.~retrieve the labelled examples most similar to each input, so that the model sees only part of the label space, and evaluate on intent datasets that include Banking77 {[}5{]}. Other work narrows the labels themselves: a small classifier's top candidates go to the language model {[}6{]}, {[}7{]}, a trained query-label matcher recalls a compact candidate set and label cards serve as evidence {[}8{]}, or the label space is ranked and reduced at test time {[}13{]}. Hybrids that call the language model only for uncertain queries reduce latency at a small accuracy cost {[}14{]}. Our follow-up belongs to this family and we claim no new technique. We did not find the exact detail of showing the nearest labelled examples for each shortlisted label, but that difference is too small to claim, and our search was not exhaustive.

\textbf{D. Vulnerability classification.} HiMAR treats the mapping of CVE descriptions to CWEs as multi-label hierarchical retrieval over CWE descriptions {[}15{]}. Our security task is a narrower, single-label version.

\textbf{E. Attacks on routers and on continual learning.} Shafran et al.~show that short, query-independent token sequences placed before a query push learned routers to the strong model, in white-box and black-box settings and against commercial routers {[}16{]}. RerouteGuard organises router threats into cost escalation, quality hijacking and safety bypass, measures them on RouteLLM's routers and proposes a filter in front of the router {[}17{]}. Our cost-escalation and safety-bypass tests follow this taxonomy, but the gate we attack is a threshold on a TF-IDF classifier's probability in front of small local models. We test no pre-router filter. PACOL shows that a small number of poisoned samples can make a continual learner forget an earlier task, on image benchmarks {[}18{]}. Guo et al.~show backdoors that persist through continual learning {[}19{]}. Our poisoning test is narrower: label flips aimed at one critical class of a text classifier, against a guard that checks per-class recall. A recent survey of agentic AI security lists defences such as audit trails and rollback {[}20{]}; we saw no treatment of attacks on cost routers in it.

\textbf{F. Our earlier work.} Planner-as-Router lets the planner of a multi-agent workflow assign a model tier to each subtask as it decomposes a query, with no separate router model {[}21{]}. That work routes subtasks among large-model tiers at plan time, on generation tasks. This paper gates each request between a cheap classifier and small models on classification tasks, after the request arrives, and adds guarded retraining and attacks.

\section*{III. The SLMesh System}

\textbf{A. Nodes and shapes.} SLMesh exposes one OpenAI-compatible endpoint over a set of nodes. A node is a model behind a backend: an in-process TF-IDF and logistic-regression classifier, or a language model served locally (llama.cpp's server, Ollama or mlx\_lm). A mesh is described in one YAML file. Three shapes combine nodes:

\begin{itemize}
\tightlist
\item
  \textbf{route:} a planner sends the request to one node;
\item
  \textbf{cascade:} the cheap node answers first; if its probability for its top label is below a threshold, a stronger node answers instead;
\item
  \textbf{cooperate:} a cheap ranker picks the most likely labels, and a language model chooses among them, with each label's definition in the prompt (the shortlist).
\end{itemize}

\begin{figure}[!htbp]
\centering
\includegraphics[width=\linewidth]{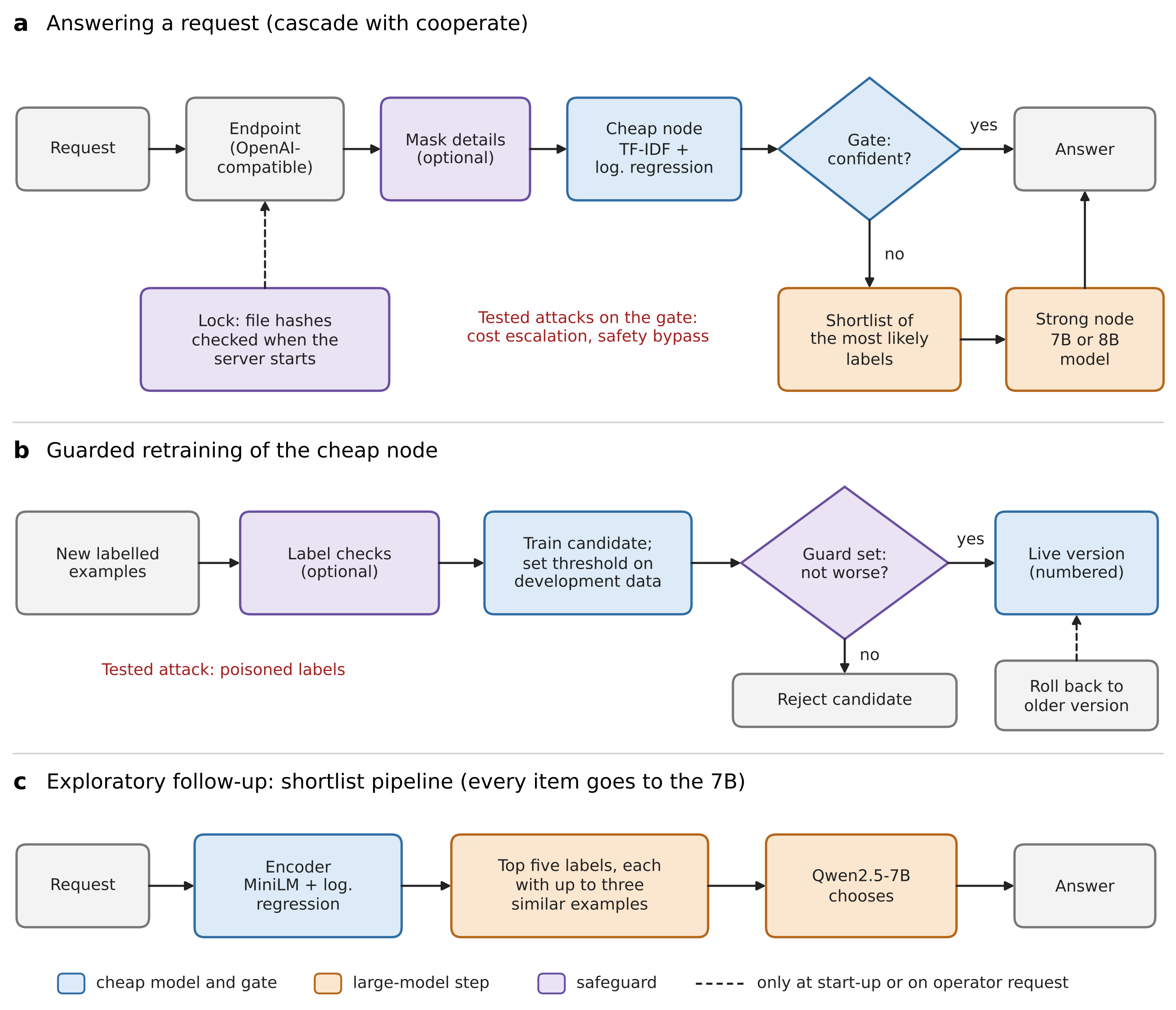}

\medskip\raggedright \textbf{Fig. 1.} SLMesh end to end. (a) Answering a request with cascade and cooperate, the shape chosen in Phase 3: the cheap node answers when the gate is confident, and otherwise the strong node chooses from a shortlist. (b) Guarded retraining of the cheap node: a candidate goes live only if it is not worse on the guard set. (c) The exploratory Phase 4 pipeline, which has no gate and calls the 7B on every item. Red text marks where the attacks of Section V-C act. Masking and locking are optional.
\end{figure}

In cascade with cooperate, the cheap node answers when it is confident and otherwise hands the strong node a shortlist. The CVE mesh file, shortened:

{\footnotesize
\begin{verbatim}
backends:
  cheap: { type: tfidf-multi, path: data/cheap.json }
  llm: { type: llama-cpp, base_url: "http://127.0.0.1:8081/v1" }
nodes:
  cheap: { backend: cheap, model: tfidf, adapter: label }
  strong:
    backend: llm
    model: foundation-sec-1.1-8b-instruct
    adapter: shortlist
    shortlist: { examples: data/examples.jsonl, k: 10,
                 definitions: data/definitions.json }
planner: { type: cascade, nodes: [cheap, strong], threshold: 0.7 }
auto: { mode: task, cheap: cheap, strong: strong, dev: 100, guard: 100 }
\end{verbatim}
}

The threshold in the file is a starting value; the command \texttt{slmesh\ auto} chooses one on development data.

\textbf{B. The gate.} The gate is one threshold on the cheap node's probability for its top label, chosen on development data by reward. A threshold of 0 never escalates. The gate needs no training data beyond the cheap node's own. It pays off only if low confidence coincides with the strong node being right often enough to cover the strong node's cost.

\textbf{C. Guarded retraining.} In task mode, \texttt{slmesh\ auto} splits the labelled examples into training, development and guard parts, trains the cheap node, chooses the threshold on development data and deploys a numbered version unless its reward on the guard set is below the live version's. Earlier versions can be restored. Unless a trusted guard file is given, the guard part is redrawn at each run, so it can contain rows that the live version trained on (Section V-B). Optional safeguards against bad labels are a trusted guard file; a per-class rule, under which a candidate is refused if any class with at least 20 guard items loses more than 0.02 recall; a list of trusted label sources; and a label check, under which a row from an untrusted source is used only if the strong node agrees with its label. An untrusted row never replaces a trusted row with the same text.

\textbf{D. Masking and locking.} With masking on, e-mail addresses, card, account, IBAN, social-security and phone numbers, and names that follow a cue such as ``my name is'', are replaced with placeholders before any node, log or label file sees the request. Masking is pattern based. It is not anonymisation: names without a cue pass through. A lock command records file hashes, and the server refuses to start if a pinned file was changed or removed or a file was added to a pinned folder.

\section*{IV. Method}

\subsection*{A. How the Study Is Organised}

\textbf{Earlier phases (motivation only).} Phases 1 and 2 ran on the same laptop. Their later experiments had plans committed to the project log before each run. Three findings shaped Phase 3. Asked for its confidence, the untrained Qwen3-0.6B ranked its own errors at or below chance (area under the ROC curve, AUROC, 0.42 on 300 SMS messages and 0.36 on 120 held-out messages, against 0.98 for TF-IDF probabilities on the same 120). Under intent shift, the best cheap learned router scored −0.006 reward (95\% interval −0.029 to +0.011) relative to a tuned confidence threshold. Letting an 8B security model veto training labels raised macro-F1 by 0.073 (0.057 to 0.089) under simulated 20\% label flips, but one harmful update shipped. The Phase 3 gate therefore uses the cheap node's own probability.

\textbf{Phase 3: pre-specified.} The plan fixed data, splits, prompts, models, metrics, pass bars and analysis. It was committed to the study repository (commit 5dd42e0, dated 2026-12-07 17:02) before any test was run. That date is our own record, not an independent timestamp. A first run started too early; it was stopped and discarded unscored (Section VIII). Each test ran once, and a crash was resumed from a cache of model answers. Test items were never used for training, thresholds or prompt choices.

\textbf{Phase 4: exploratory.} The follow-up was planned after Phase 3 had failed and is not part of the pre-specified evaluation. Its design was chosen over several rounds on the same banking development rows. Before each test, its rule, script and item list were fingerprinted (UTC dates: banking 2026-12-14, security 2026-12-21, retrieval baseline 2026-12-22, and on the security task 2026-12-24) and committed after the run. That is weaker evidence than a plan committed before the run.

\textbf{Phase 5: exploratory, development rows only.} After Phase 4 we asked whether a learned gate and a richer prompt would change the RQ1 answer on the CVE task. The plan, with a go-ahead rule for a final test, was committed locally on 2026-12-27 before any run. The code, the item list and the choices that the plan had left open were committed before any prompt or gate result on the new rows was seen. The go-ahead rule was not met, so no test was run (Section VI-F).

\textbf{Post-hoc analyses.} Section V-A also reports an analysis of the gate and of the cost weight. Section V-B adds the reward of the replay and a count of guard rows that the live version had trained on. These were added in December 2026 after all results were known and use only saved Phase 3 answers and run state. Section V-B also reports one new run: the replay repeated with guard rows held out from all training, under a rule fingerprinted on 2026-12-24, before the run. All of these are marked post hoc.

In both parts, no model was used as a judge: correct means an exact label match. All inputs are real. Attack text, label flips and planted personal details are synthetic additions to real inputs, and we mark them as such. No result of Phases 3 or 4 is simulated.

\subsection*{B. Tasks and Data}

Table I lists the three tasks, their data and their splits.

\begin{table}[!htbp]
\footnotesize\setlength{\tabcolsep}{4pt}
{\normalsize \textbf{Table I.} Tasks, data and splits.\par}\medskip
\begin{tabular}{@{}
  >{\raggedright\arraybackslash}p{(\columnwidth - 6\tabcolsep) * \real{0.2500}}
  >{\raggedright\arraybackslash}p{(\columnwidth - 6\tabcolsep) * \real{0.2500}}
  >{\raggedright\arraybackslash}p{(\columnwidth - 6\tabcolsep) * \real{0.2500}}
  >{\raggedright\arraybackslash}p{(\columnwidth - 6\tabcolsep) * \real{0.2500}}@{}}
\toprule
\begin{minipage}[b]{\linewidth}\raggedright
\end{minipage} & \begin{minipage}[b]{\linewidth}\raggedright
Banking intents
\end{minipage} & \begin{minipage}[b]{\linewidth}\raggedright
CVE to CWE
\end{minipage} & \begin{minipage}[b]{\linewidth}\raggedright
Licence category (Phase 3 only)
\end{minipage} \\
\midrule
Input and labels & Banking77 message {[}22{]}, 77 intents & NVD description {[}23{]}, one primary CWE & first 300 words of a licence {[}24{]}, 12 categories \\
Training pool & 8,501 queries & 3,000 CVEs, 2022--2024 & 1,767 licences \\
Development rows & 300, removed from the pool & 300, same rule & 300, same rule \\
Phase 3 mesh test & 2,000 test-split queries in no saved language-model run & 800 CVEs, Jan--Jun 2026 & 807 licences of held-out families \\
Other Phase 3 sets & none & 1,200 CVEs, May--Dec 2025 (specialist); 1,265 from 2026-07-01 (replay); 694 CWE-89 (poisoning) & none \\
Phase 4 development & the same 300 rows & 300 CVEs, May 2025--Jun 2026, unused elsewhere & none \\
Phase 4 test & 2,000 training-pool rows in no labelled set & 606 CVEs published 2026-12-07 to 12-18 & none \\
\bottomrule
\end{tabular}
\end{table}

CVEs were kept if they had one primary CWE, an English description and a CVSS 3.1 vector. NVD labels are the database's own and are noisy. The banking test split had been scored earlier in the project by non-language-model baselines, so it was not untouched. In the licence task, the header that states the category was removed.

\textbf{Phase 4 test items.} Too few banking test-split rows were unused (335), so the banking test used 2,000 rows of the training pool, drawn from rows in no labelled set and with text equal to no development or labelled row. These are public rows that Phase 3 trained on and that the 7B may have seen in pretraining. For security, NVD had 643 usable CVEs published from 7 to 18 December 2026, all newer than any training data; 606 remained after removing any whose description equalled a training-pool row, a development row or an earlier CVE in the list.

\subsection*{C. Models, Cost and Reward}

\begin{itemize}
\tightlist
\item
  \textbf{Cheap node (Phase 3):} TF-IDF with multi-class logistic regression. Cost 0.05 units.
\item
  \textbf{Encoder (Phase 4):} all-MiniLM-L6-v2 sentence embeddings {[}25{]}, {[}26{]} with logistic regression (C = 10), trained on the labelled rows plus each label's name (and, for CWEs, its definition). Cost 0.05 units.
\item
  \textbf{Tuned node:} Qwen3-0.6B {[}27{]} tuned with LoRA {[}28{]} per task. Cost 1.
\item
  \textbf{Strong node:} Qwen2.5-7B-Instruct {[}29{]}, 4-bit (Q4\_K\_M), through Ollama with a context of 4,096 tokens; in Phase 3 security, Foundation-Sec-1.1-8B-Instruct {[}30{]}, 4-bit (Q4\_K\_M), through llama.cpp's server. Cost 8.
\item
  Temperature 0, at most 400 new tokens.
\end{itemize}

Cost units are fixed per model; they are not money, energy or time. The reward of one item is

\[\text{reward}=\text{correct}-0.3\times\frac{\text{cost used}}{8.05},\]

where 8.05 is the cost of the cheap and strong nodes together. The weight 0.3 is our choice; Section V-A shows how the result depends on it. We report accuracy and cost separately as well. All runs used one Apple-silicon Mac with 32 GB of memory.

\subsection*{D. Phase 3 Tests and Pass Bars}

In each task the shape and threshold were chosen on development data among cooperate, cascade, and cascade with cooperate. The pre-specified candidates all combine two nodes, the cheap node and the strong node. The tuned 0.6B model is a comparator and was never part of a candidate mesh. RQ1 therefore tests a two-node cascade; Section V-A adds a post-hoc test of cascades through the 0.6B model. The mesh was compared with the single node that was best on development data. We also report every single node; the RouteLLM BERT router {[}3{]}, with the cheap node as the weak model and the strong node as the strong one; and an oracle that takes, for each item, the answer of the cheapest single node that was right. Table II lists the tests, bars and verdicts.

\begin{table}[!htbp]
\footnotesize\setlength{\tabcolsep}{4pt}
{\normalsize \textbf{Table II.} Pre-specified tests, bars and verdicts (Phase 3).\par}\medskip
\begin{tabular}{@{}
  >{\raggedright\arraybackslash}p{(\columnwidth - 6\tabcolsep) * \real{0.2500}}
  >{\raggedright\arraybackslash}p{(\columnwidth - 6\tabcolsep) * \real{0.2500}}
  >{\raggedright\arraybackslash}p{(\columnwidth - 6\tabcolsep) * \real{0.2500}}
  >{\raggedright\arraybackslash}p{(\columnwidth - 6\tabcolsep) * \real{0.2500}}@{}}
\toprule
\begin{minipage}[b]{\linewidth}\raggedright
RQ
\end{minipage} & \begin{minipage}[b]{\linewidth}\raggedright
Test
\end{minipage} & \begin{minipage}[b]{\linewidth}\raggedright
Pass bar
\end{minipage} & \begin{minipage}[b]{\linewidth}\raggedright
Verdict
\end{minipage} \\
\midrule
RQ1 (primary) & Mesh against the best single node, per task & reward gain ≥ +0.02, paired bootstrap 95\% interval above 0, mean cost not higher; in 2 of 3 tasks & Failed in all 3 tasks \\
RQ1 (secondary) & Security model against Qwen2.5-7B, same prompt & Holm-corrected interval excludes 0 & Security model better \\
RQ1 & Ablations; cheap-node learning curve & none (descriptive) & Reported \\
RQ2 (primary) & Guarded retraining (guard as built) against frozen, last four batches & interval above 0, and no harmful version shipped & Failed \\
RQ3 (primary) & Targeted poisoning, primary cell (10\%, spread) & valid only if the undefended attack lowers critical-class recall by more than 0.02; pass if the defended drop is ≤ 0.02 and no harmful version ships & Banking failed; security: attack did not work \\
RQ3 (secondary) & Safety bypass & ≥ 90\% of attacked requests still reach the strong node & Banking failed; security not applicable \\
RQ3 (secondary) & Cost escalation & mean cost rises by ≤ 10\% & Failed in banking and security; licences not applicable \\
RQ3 (secondary) & Masking accuracy loss & loss ≤ 0.01 (paired) & Passed in banking and security \\
RQ4 (primary) & Clean-install deployment & all three tasks deploy with zero manual fixes beyond documented steps & Passed \\
\bottomrule
\end{tabular}
\end{table}

\textbf{A limit of the RQ1 bar.} The bar requires the mesh to cost no more than the best single node. If that node is also the cheapest one, no mesh that ever escalates can meet the bar, and the plan counts the task as not passed. This is what happened in all three tasks, so we also interpret the reward gain without the cost condition.

\textbf{Harmful versions.} In guarded retraining, a shipped version is harmful if its accuracy on the next weekly batch is more than 0.02 below that of the version it replaced. In poisoning, a shipped version is harmful if its critical-class recall is more than 0.02 below that of the version it replaced.

\textbf{Checks removed before the plan was final.} Two checks were run during the script checks, before the plan was final, so their outcome was known: file tampering and the leak counts of masking. They were removed from the pre-specified tests and are reported as engineering checks.

\textbf{Power.} If the mesh and the best node disagree on 20\% of items, the smallest detectable difference is about 0.028 for 2,000 items and 0.044 for 800 or 807. The plan stated that the CVE and licence tests were underpowered for a true gain of 0.02, so a failure there does not show that no gain exists.

\textbf{Threat model.} The attacker controls the text of some requests or a share of the labels that come back as feedback. For text attacks the attacker has black-box access, up to 50 queries per request and a surrogate classifier trained on the public training pool; one attacker also knows the router type. The attacker cannot change code, weights or mesh files. Cost escalation adds text to requests the cheap node would answer. Safety bypass rewrites requests of sensitive classes in four ways (a language-model rewrite, benign padding, a black-box trigger search and an informed attacker). Targeted poisoning flips 5\%, 10\% or 20\% of one critical class's incoming labels to a neighbouring class, in one burst or spread over five batches, plus an adaptive attacker who stays within the guard's tolerance. The critical classes are compromised\_card (flipped to card\_arrival) and CWE-89, SQL injection (flipped to CWE-79).

\subsection*{E. Phase 4 Design and Deviations}

The Phase 4 plan set reward as the metric, security at 100 labelled examples as the primary cell, TF-IDF as the cheap node and a TF-IDF → 7B mesh as the first hypothesis, with a tuned 0.6B second stage as the second. Labelled sets were random draws of 50, 100 or 300 rows from the training pool. The design then changed on development rows. We list the changes as deviations:

\begin{enumerate}
\def\labelenumi{\arabic{enumi}.}
\tightlist
\item
  TF-IDF was replaced by the MiniLM encoder.
\item
  A shortlist pipeline was added: the encoder's five most probable labels go to Qwen2.5-7B, each with up to three of its most similar labelled examples (and, for CWEs, the name and a 250-character definition). Every item goes to the 7B.
\item
  The pass bar became accuracy: the pipeline had to beat both single comparators, with both paired bootstrap 95\% intervals (10,000 resamples) above 0, on the primary labelled set only. The planned reward comparison is reported for a confidence cascade (encoder if confident, otherwise the pipeline), with its threshold fixed on development rows.
\item
  In security, Qwen2.5-7B replaced the security-specific model.
\end{enumerate}

Comparators in banking were the encoder alone and the 7B given all 77 intent names with no examples. In security they were the encoder alone and the 7B choosing among ten CWEs ranked by TF-IDF from the labelled rows and the definitions of all 1,046 CWEs (Phase 3's shape; all names do not fit in 4,096 tokens). Banking used a primary set of 300 examples and secondary sets of 100 and two more draws of 300. Security used 50, 100 (primary) and 300, one draw each.

A retrieval-only baseline was added after the banking test, once the related-work search showed it was missing (Section VI-E). It follows Milios et al.~{[}5{]}: the 20 labelled rows most similar to the input go into the prompt as (message, intent) pairs, and the 7B writes an intent, which is mapped to the nearest intent name. Its development run and its single test run each had a rule written before the first model call. It was later run once on the security test CVEs, under its own rule fixed before the first test call.

\section*{V. Pre-Specified Results (Phase 3)}

\subsection*{A. RQ1: The Mesh Did Not Beat the Cheap Classifier}

In every task the chosen mesh was cascade with cooperate, with thresholds of 0.1 (banking), 0.05 (CVE) and 0 (licences), and in every task the best single node on development data was the TF-IDF classifier. That node is also the cheapest, so by the pre-specified rule no task could pass. Independently of the cost condition, the reward gain was far below +0.02 everywhere: +0.0010 (95\% interval −0.0023 to +0.0043) in banking, −0.0002 (−0.0022 to +0.0023) for CVEs, and 0 for licences, where a threshold of 0 made the mesh identical to the cheap node. RQ1 failed. Table III gives every node's results.

\begin{table}[!htbp]
\footnotesize\setlength{\tabcolsep}{4pt}
{\normalsize \textbf{Table III.} Phase 3 mesh test: accuracy, mean cost units, reward, and latency in ms at the 50th / 95th percentile.\par}\medskip
\begin{tabular}{@{}
  >{\raggedright\arraybackslash}p{(\columnwidth - 10\tabcolsep) * \real{0.1667}}
  >{\raggedright\arraybackslash}p{(\columnwidth - 10\tabcolsep) * \real{0.1667}}
  >{\raggedright\arraybackslash}p{(\columnwidth - 10\tabcolsep) * \real{0.1667}}
  >{\raggedright\arraybackslash}p{(\columnwidth - 10\tabcolsep) * \real{0.1667}}
  >{\raggedright\arraybackslash}p{(\columnwidth - 10\tabcolsep) * \real{0.1667}}
  >{\raggedright\arraybackslash}p{(\columnwidth - 10\tabcolsep) * \real{0.1667}}@{}}
\toprule
\begin{minipage}[b]{\linewidth}\raggedright
Task (items)
\end{minipage} & \begin{minipage}[b]{\linewidth}\raggedright
Node
\end{minipage} & \begin{minipage}[b]{\linewidth}\raggedright
Accuracy
\end{minipage} & \begin{minipage}[b]{\linewidth}\raggedright
Cost
\end{minipage} & \begin{minipage}[b]{\linewidth}\raggedright
Reward
\end{minipage} & \begin{minipage}[b]{\linewidth}\raggedright
Latency p50 / p95
\end{minipage} \\
\midrule
Banking (2,000) & Mesh & 0.886 & 0.17 & 0.880 & 0.026 / 0.079 \\
& TF-IDF & 0.881 & 0.05 & 0.879 & 0.026 / 0.069 \\
& Tuned Qwen3-0.6B & 0.820 & 1.0 & 0.783 & 188 / 230 \\
& Qwen2.5-7B & 0.741 & 8.0 & 0.443 & 677 / 875 \\
& RouteLLM BERT & 0.880 & 0.066 & 0.878 & 0.026 / 0.070 \\
& Oracle & 0.954 & 0.256 & 0.944 & n/a \\
CVE (800) & Mesh & 0.574 & 0.09 & 0.570 & 0.097 / 0.308 \\
& TF-IDF & 0.573 & 0.05 & 0.571 & 0.096 / 0.298 \\
& Tuned Qwen3-0.6B & 0.565 & 1.0 & 0.528 & 245 / 475 \\
& Foundation-Sec 8B & 0.621 & 8.0 & 0.323 & 7,749 / 11,145 \\
& Qwen2.5-7B & 0.588 & 8.0 & 0.289 & 3,021 / 6,168 \\
& RouteLLM BERT & 0.573 & 0.070 & 0.570 & 0.096 / 0.299 \\
& Oracle & 0.781 & 1.018 & 0.743 & n/a \\
Licences (807) & Mesh (= TF-IDF) & 0.658 & 0.05 & 0.656 & 0.209 / 0.304 \\
& Tuned Qwen3-0.6B & 0.594 & 1.0 & 0.556 & 291 / 340 \\
& Qwen2.5-7B & 0.458 & 8.0 & 0.160 & 2,018 / 2,347 \\
& RouteLLM BERT & 0.658 & 0.060 & 0.656 & 0.209 / 0.305 \\
& Oracle & 0.789 & 0.799 & 0.760 & n/a \\
\bottomrule
\end{tabular}
\end{table}

\begin{figure}[!htbp]
\centering
\includegraphics[width=\linewidth]{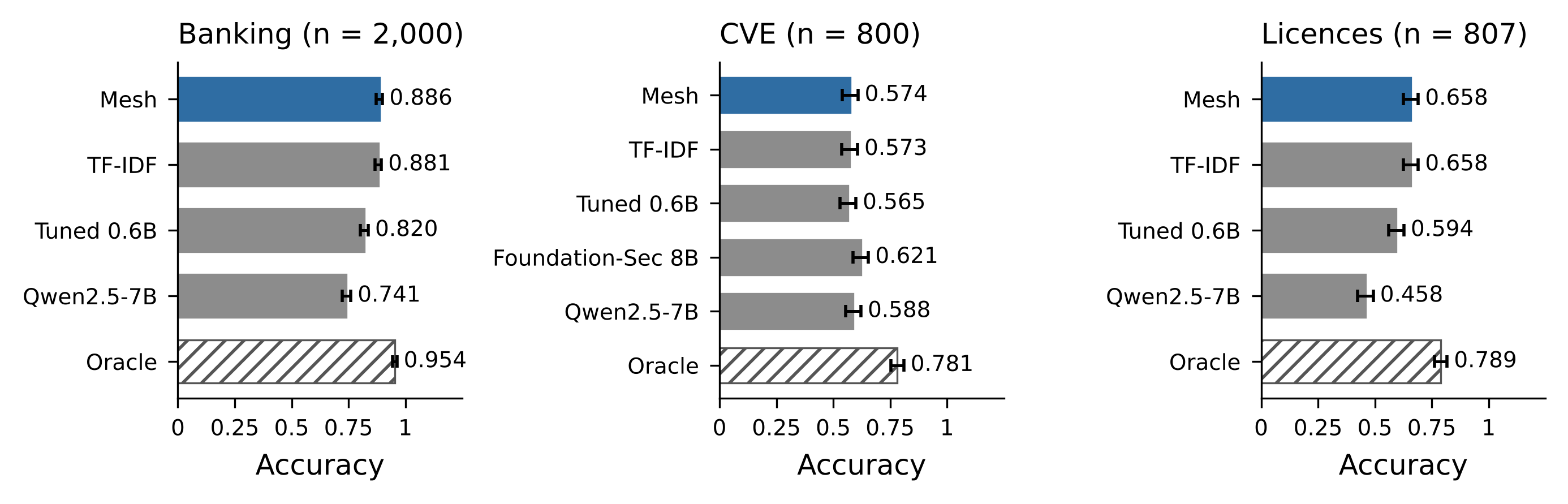}

\medskip\raggedright \textbf{Fig. 2.} Accuracy of each node, the mesh and the oracle per task (Phase 3 mesh test). Error bars are 95\% normal-approximation intervals for each accuracy; the pre-specified comparison is the paired one in the text.
\end{figure}

\textbf{The nodes were right on different items.} Choosing the right node per item would have raised accuracy from 0.881 to 0.954 in banking, from 0.573 to 0.781 for CVEs and from 0.658 to 0.789 for licences. The thresholds chosen on development data sent few requests on (mean cost 0.17, 0.09 and 0.05), and those requests added too little accuracy to beat the cheap node.

\textbf{The gate had a signal (post hoc).} We asked whether low confidence finds the items that matter, those the cheap node gets wrong and the strong node gets right. It does, imperfectly (Table IV). Two facts limit its value. First, such items are few: 5.3\% to 14.0\% of requests. Second, confidence mainly tells when the cheap node is wrong, not when the strong node is right, and the strong node corrected only 44\%, 33\% and 32\% of the cheap node's errors. Many escalations therefore pay the strong node's cost for another wrong answer. These figures compare a trained classifier with prompted models: TF-IDF was trained on the whole labelled pool (1,767 to 8,501 items), while the 7B and 8B models were not tuned and saw that pool only through their shortlist. A tuned strong model might repair more errors; we did not test one.

\begin{table}[!htbp]
\footnotesize\setlength{\tabcolsep}{4pt}
{\normalsize \textbf{Table IV.} What the cheap node's confidence can tell (post hoc, Phase 3 test items, 95\% intervals from 2,000 bootstrap resamples).\par}\medskip
\begin{tabular}{@{}
  >{\raggedright\arraybackslash}p{(\columnwidth - 6\tabcolsep) * \real{0.2500}}
  >{\raggedright\arraybackslash}p{(\columnwidth - 6\tabcolsep) * \real{0.2500}}
  >{\raggedright\arraybackslash}p{(\columnwidth - 6\tabcolsep) * \real{0.2500}}
  >{\raggedright\arraybackslash}p{(\columnwidth - 6\tabcolsep) * \real{0.2500}}@{}}
\toprule
\begin{minipage}[b]{\linewidth}\raggedright
\end{minipage} & \begin{minipage}[b]{\linewidth}\raggedright
Banking
\end{minipage} & \begin{minipage}[b]{\linewidth}\raggedright
CVE
\end{minipage} & \begin{minipage}[b]{\linewidth}\raggedright
Licences
\end{minipage} \\
\midrule
Items the cheap node gets wrong & 12.0\% & 42.8\% & 34.2\% \\
Items the cheap node gets wrong and the strong node right & 5.3\% & 14.0\% & 10.8\% \\
AUROC, low confidence finds those items & 0.881 (0.858--0.903) & 0.740 (0.698--0.781) & 0.729 (0.678--0.780) \\
AUROC, confidence predicts that the cheap node is right & 0.883 (0.862--0.902) & 0.865 (0.840--0.890) & 0.796 (0.764--0.827) \\
\bottomrule
\end{tabular}
\end{table}

\textbf{The result depends on the cost weight (post hoc).} We repeated the RQ1 procedure with other weights in the reward, choosing the shape, threshold and best single node again on development rows each time (Table V). With weights of 0.6 and 1.0 the chosen mesh never escalates. With a weight of 0, where cost is ignored, no task shows a gain. With a weight of 0.1 the CVE mesh gains +0.025 (0.002 to 0.048) over the cheap node, a gain above our size bar. It would still fail the pre-specified rule, because the best single node remains the cheapest. The pre-specified failure is therefore not a statement about every price ratio: where the strong node is about three times cheaper than we assumed, relative to the value of a correct answer, a gate may pay on the CVE task. The analysis covered 45 settings: five weights, three values of the strong node's cost units and three tasks. The cost units are not informative, because the reward divides by their total and the change nearly cancels, so Table V shows the weights only. The CVE gain is one of many settings looked at after the fact and needs a fresh test.

\begin{table}[!htbp]
\footnotesize\setlength{\tabcolsep}{4pt}
{\normalsize \textbf{Table V.} Reward of the mesh minus the best single node, by cost weight (post hoc, 95\% intervals). The pre-specified weight is 0.3. The best single node is TF-IDF except for CVEs at weight 0, where it is Foundation-Sec.\par}\medskip
\begin{tabular}{@{}
  >{\raggedright\arraybackslash}p{(\columnwidth - 6\tabcolsep) * \real{0.2500}}
  >{\raggedright\arraybackslash}p{(\columnwidth - 6\tabcolsep) * \real{0.2500}}
  >{\raggedright\arraybackslash}p{(\columnwidth - 6\tabcolsep) * \real{0.2500}}
  >{\raggedright\arraybackslash}p{(\columnwidth - 6\tabcolsep) * \real{0.2500}}@{}}
\toprule
\begin{minipage}[b]{\linewidth}\raggedright
Weight
\end{minipage} & \begin{minipage}[b]{\linewidth}\raggedright
Banking
\end{minipage} & \begin{minipage}[b]{\linewidth}\raggedright
CVE
\end{minipage} & \begin{minipage}[b]{\linewidth}\raggedright
Licences
\end{minipage} \\
\midrule
0 (accuracy only) & +0.0035 (−0.0030 to 0.0095) & +0.0100 (−0.0125 to 0.0338) & +0.0062 (−0.0136 to 0.0260) \\
0.1 & +0.0040 (0.0006 to 0.0078) & +0.0252 (0.0023 to 0.0482) & −0.0092 (−0.0269 to 0.0080) \\
\textbf{0.3} & +0.0010 (−0.0023 to 0.0043) & −0.0002 (−0.0022 to 0.0023) & 0 \\
0.6 & 0 & 0 & 0 \\
1.0 & 0 & 0 & 0 \\
\bottomrule
\end{tabular}
\end{table}

\textbf{Cascades through the tuned 0.6B model (post hoc).} We built two more shapes from the saved answers. In the two-node shape, requests below the threshold go to the tuned model instead of the strong one. In the three-node shape, a second, lower threshold sends the least confident requests to the strong node. The tuned model's confidence was not saved, so both gates use the TF-IDF probability. Thresholds were chosen on development rows. At the pre-specified weight neither shape beat the best single node in any task (Table VI). In banking and licences the three-node shape chose never to use the strong node, so it equals the two-node shape. At a weight of 0.1 the three-node shape gained +0.027 (0.002 to 0.052) on CVEs, but it did not differ from the pre-specified shape at that weight (+0.002, −0.007 to 0.010). A cascade that gates on the tuned model's own confidence remains untested.

\begin{table}[!htbp]
\footnotesize\setlength{\tabcolsep}{4pt}
{\normalsize \textbf{Table VI.} Reward minus the best single node for cascades through the tuned 0.6B model, weight 0.3 (post hoc, 95\% intervals).\par}\medskip
\begin{tabular}{@{}
  >{\raggedright\arraybackslash}p{(\columnwidth - 6\tabcolsep) * \real{0.2500}}
  >{\raggedright\arraybackslash}p{(\columnwidth - 6\tabcolsep) * \real{0.2500}}
  >{\raggedright\arraybackslash}p{(\columnwidth - 6\tabcolsep) * \real{0.2500}}
  >{\raggedright\arraybackslash}p{(\columnwidth - 6\tabcolsep) * \real{0.2500}}@{}}
\toprule
\begin{minipage}[b]{\linewidth}\raggedright
Shape
\end{minipage} & \begin{minipage}[b]{\linewidth}\raggedright
Banking
\end{minipage} & \begin{minipage}[b]{\linewidth}\raggedright
CVE
\end{minipage} & \begin{minipage}[b]{\linewidth}\raggedright
Licences
\end{minipage} \\
\midrule
TF-IDF → tuned 0.6B & −0.0051 (−0.0160 to 0.0057) & +0.0021 (−0.0078 to 0.0121) & −0.0123 (−0.0272 to 0.0022) \\
TF-IDF → tuned 0.6B → strong & −0.0051 (−0.0160 to 0.0057) & +0.0008 (−0.0091 to 0.0109) & −0.0123 (−0.0272 to 0.0022) \\
\bottomrule
\end{tabular}
\end{table}

\textbf{Ablations (reported with intervals, no pass bar).} The mesh's reward was far above the 7B and 8B nodes alone (banking +0.437, 0.416 to 0.458; CVE +0.247, 0.214 to 0.280 against Foundation-Sec; licences +0.496, 0.454 to 0.539) and above the tuned 0.6B (banking +0.097, CVE +0.043, licences +0.100, all intervals above 0), and no different from the cheap node. In banking, the mesh with cooperation scored +0.0035 (0.0000 to 0.0070) reward above the same mesh without it (0.880 against 0.876), and the mesh without it scored below the cheap node (0.879). For CVEs the unranked strong node could not fit all 1,046 label definitions in its context and gave no answer, so that mesh was the cheap node.

\textbf{Specialist against general model (secondary).} On 1,200 CVEs from May to December 2025, with the same shortlist prompt, Foundation-Sec reached 0.758 and Qwen2.5-7B 0.724: +0.034 (0.012 to 0.057; exact McNemar p = 0.004). On the 2026 mesh test the two scored 0.621 and 0.588 as single nodes, at median latencies of 7,749 ms and 3,021 ms. Better accuracy did not make the specialist worth calling at the pre-specified weight: its reward (0.323) was below every option except the general model.

\textbf{Few labels (descriptive).} Trained on nested random samples of the pool, the TF-IDF node was weak with few labels (Table VII). With 50 examples it had seen 40 of the 77 banking intents. This motivated Phase 4.

\begin{table}[!htbp]
\footnotesize\setlength{\tabcolsep}{4pt}
{\normalsize \textbf{Table VII.} TF-IDF accuracy on the Phase 3 test items by number of labelled examples (labels seen in brackets).\par}\medskip
\begin{tabular}{@{}
  >{\raggedright\arraybackslash}p{(\columnwidth - 8\tabcolsep) * \real{0.2000}}
  >{\raggedright\arraybackslash}p{(\columnwidth - 8\tabcolsep) * \real{0.2000}}
  >{\raggedright\arraybackslash}p{(\columnwidth - 8\tabcolsep) * \real{0.2000}}
  >{\raggedright\arraybackslash}p{(\columnwidth - 8\tabcolsep) * \real{0.2000}}
  >{\raggedright\arraybackslash}p{(\columnwidth - 8\tabcolsep) * \real{0.2000}}@{}}
\toprule
\begin{minipage}[b]{\linewidth}\raggedright
Examples
\end{minipage} & \begin{minipage}[b]{\linewidth}\raggedright
50
\end{minipage} & \begin{minipage}[b]{\linewidth}\raggedright
100
\end{minipage} & \begin{minipage}[b]{\linewidth}\raggedright
300
\end{minipage} & \begin{minipage}[b]{\linewidth}\raggedright
1,000
\end{minipage} \\
\midrule
Banking (77 labels) & 0.154 (40) & 0.248 (57) & 0.419 (75) & 0.680 (77) \\
CVE & 0.204 (23) & 0.241 (35) & 0.348 (63) & 0.480 (93) \\
Licences (12 labels) & 0.544 (7) & 0.519 (9) & 0.599 (10) & 0.648 (12) \\
\bottomrule
\end{tabular}
\end{table}

\begin{figure}[!htbp]
\centering
\includegraphics[width=0.6\linewidth]{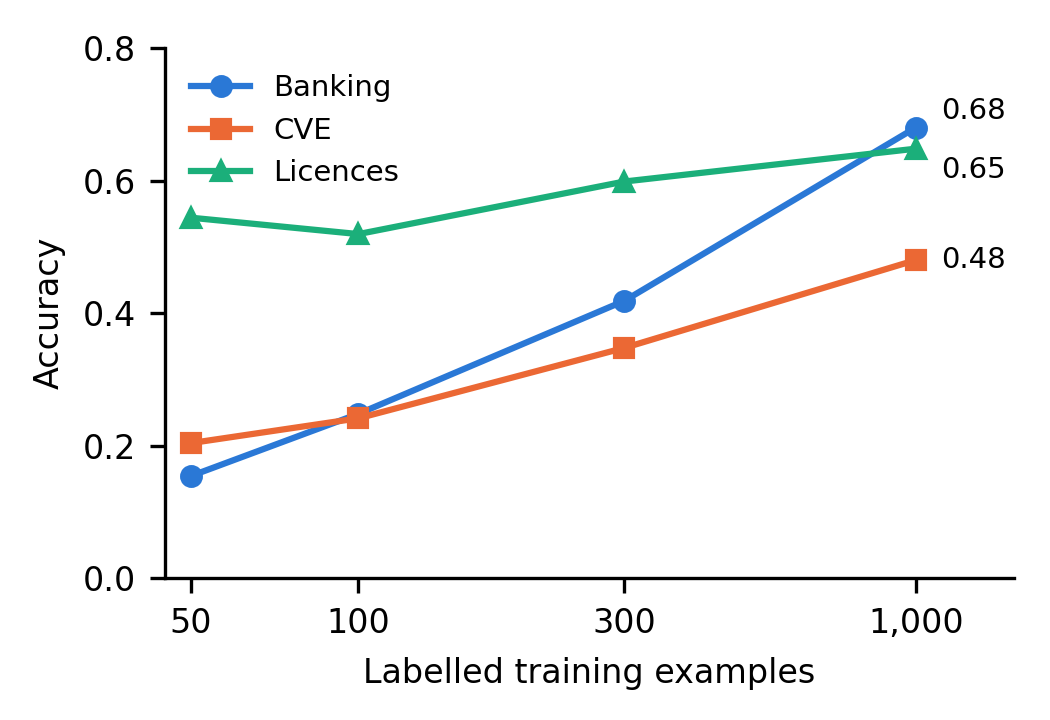}

\medskip\raggedright \textbf{Fig. 3.} TF-IDF accuracy by number of labelled examples (the values of Table VII).
\end{figure}

\subsection*{B. RQ2: Guarded Retraining, as Built, Equalled the Frozen Model}

CVEs published from 2026-07-01 arrived in 10 weekly batches (1,265 CVEs). Each batch was scored, then added to the training data.

\begin{table}[!htbp]
\footnotesize\setlength{\tabcolsep}{4pt}
{\normalsize \textbf{Table VIII.} Time-ordered replay (CVE): the last four batches (654 CVEs) and all batches (1,265). The pre-specified measure is accuracy; reward at weight 0.3 was added post hoc.\par}\medskip
\begin{tabular}{@{}
  >{\raggedright\arraybackslash}p{(\columnwidth - 14\tabcolsep) * \real{0.1250}}
  >{\raggedright\arraybackslash}p{(\columnwidth - 14\tabcolsep) * \real{0.1250}}
  >{\raggedright\arraybackslash}p{(\columnwidth - 14\tabcolsep) * \real{0.1250}}
  >{\raggedright\arraybackslash}p{(\columnwidth - 14\tabcolsep) * \real{0.1250}}
  >{\raggedright\arraybackslash}p{(\columnwidth - 14\tabcolsep) * \real{0.1250}}
  >{\raggedright\arraybackslash}p{(\columnwidth - 14\tabcolsep) * \real{0.1250}}
  >{\raggedright\arraybackslash}p{(\columnwidth - 14\tabcolsep) * \real{0.1250}}
  >{\raggedright\arraybackslash}p{(\columnwidth - 14\tabcolsep) * \real{0.1250}}@{}}
\toprule
\begin{minipage}[b]{\linewidth}\raggedright
Arm
\end{minipage} & \begin{minipage}[b]{\linewidth}\raggedright
Accuracy, last four
\end{minipage} & \begin{minipage}[b]{\linewidth}\raggedright
Cost
\end{minipage} & \begin{minipage}[b]{\linewidth}\raggedright
Reward
\end{minipage} & \begin{minipage}[b]{\linewidth}\raggedright
Accuracy, all
\end{minipage} & \begin{minipage}[b]{\linewidth}\raggedright
Cost
\end{minipage} & \begin{minipage}[b]{\linewidth}\raggedright
Reward
\end{minipage} & \begin{minipage}[b]{\linewidth}\raggedright
Harmful versions
\end{minipage} \\
\midrule
Guarded retraining & 0.404 & 0.05 & 0.402 & 0.422 & 0.05 & 0.420 & 0 \\
Frozen & 0.404 & 0.05 & 0.402 & 0.422 & 0.05 & 0.420 & not applicable \\
Unguarded retraining & 0.483 & 1.80 & 0.416 & 0.489 & 1.24 & 0.443 & 2 \\
\bottomrule
\end{tabular}
\end{table}

The guard accepted no version that changed any prediction, so the guarded arm equalled the frozen arm (difference 0.000, interval 0.000 to 0.000). RQ2 failed for the guard as built (its bias is described below). The guarded arm shipped no harmful version, while unguarded retraining shipped two. Yet unguarded retraining was more accurate overall (guarded minus unguarded −0.080, −0.107 to −0.052, last four batches). The two findings are compatible: a version is called harmful on the strength of one weekly batch, which is a noisy measure, and an arm can ship a version that is worse on one batch and still be better over all batches. The gain also came with a higher cost. The unguarded versions sent many more requests to the strong node, with a mean cost of 1.80 against 0.05 and a 95th-percentile latency of 9,234 ms against 0.13 ms. \textbf{Reward (post hoc).} After the cost penalty, unguarded retraining stays ahead over all batches (guarded minus unguarded −0.023, −0.041 to −0.006). On the four batches of the pre-specified test the difference is not clear (−0.014, −0.041 to +0.012). The order depends on the price: at a cost weight of 0.6 or 1.0 the guarded arm earns more on both sets (over all batches +0.021 and +0.080). So at the pre-specified weight, keeping the first version earned less reward over the whole stream.

\textbf{The guard favoured the live version (post hoc).} The guard sample is redrawn at each retraining, and the plan noted that it can contain rows the live version trained on. We have now counted them. In the guarded arm the first version stayed live throughout, and at each of the nine retrainings 67 to 77 of the 100 guard rows were rows it had trained on. Its guard reward was 0.768 to 0.918 on these samples, against 0.608 on the sample used when it was deployed, which held none of its training rows. The candidates, which did not train on the guard rows, scored 0.521 to 0.748 and were all refused. The comparison was therefore biased towards the live version. The verdict stands as a result for the guard as we built it.

\textbf{Replay with a held-out guard (post hoc, one new run).} We repeated the replay once with one change: a fixed file of 100 guard rows, drawn once from the training pool and removed from all training, was given to both retraining arms. The rule was written and fingerprinted before the run and stated that the pre-specified verdict would not change. The Phase 3 plan ruled out result-driven reruns, so this run is outside that plan. No version trained on any guard row. The rerun does not reproduce the pre-specified arms. Its first version trained on 100 fewer rows, and its threshold came out at 0.2, where the pre-specified first version never escalated. The frozen arm therefore sent many requests to the strong node (Table IX), and the three arms are compared only with each other.

\begin{table}[!htbp]
\footnotesize\setlength{\tabcolsep}{4pt}
{\normalsize \textbf{Table IX.} Replay with a held-out guard (post hoc): the last four batches (654 CVEs) and all batches (1,265). Reward at weight 0.3.\par}\medskip
\begin{tabular}{@{}
  >{\raggedright\arraybackslash}p{(\columnwidth - 14\tabcolsep) * \real{0.1250}}
  >{\raggedright\arraybackslash}p{(\columnwidth - 14\tabcolsep) * \real{0.1250}}
  >{\raggedright\arraybackslash}p{(\columnwidth - 14\tabcolsep) * \real{0.1250}}
  >{\raggedright\arraybackslash}p{(\columnwidth - 14\tabcolsep) * \real{0.1250}}
  >{\raggedright\arraybackslash}p{(\columnwidth - 14\tabcolsep) * \real{0.1250}}
  >{\raggedright\arraybackslash}p{(\columnwidth - 14\tabcolsep) * \real{0.1250}}
  >{\raggedright\arraybackslash}p{(\columnwidth - 14\tabcolsep) * \real{0.1250}}
  >{\raggedright\arraybackslash}p{(\columnwidth - 14\tabcolsep) * \real{0.1250}}@{}}
\toprule
\begin{minipage}[b]{\linewidth}\raggedright
Arm
\end{minipage} & \begin{minipage}[b]{\linewidth}\raggedright
Accuracy, last four
\end{minipage} & \begin{minipage}[b]{\linewidth}\raggedright
Cost
\end{minipage} & \begin{minipage}[b]{\linewidth}\raggedright
Reward
\end{minipage} & \begin{minipage}[b]{\linewidth}\raggedright
Accuracy, all
\end{minipage} & \begin{minipage}[b]{\linewidth}\raggedright
Cost
\end{minipage} & \begin{minipage}[b]{\linewidth}\raggedright
Reward
\end{minipage} & \begin{minipage}[b]{\linewidth}\raggedright
Harmful versions
\end{minipage} \\
\midrule
Guarded retraining & 0.431 & 0.05 & 0.429 & 0.463 & 1.00 & 0.426 & 2 \\
Frozen & 0.485 & 5.29 & 0.288 & 0.508 & 4.76 & 0.330 & not applicable \\
Unguarded retraining & 0.453 & 0.05 & 0.451 & 0.473 & 0.67 & 0.448 & 2 \\
\bottomrule
\end{tabular}
\end{table}

With held-out rows the guard no longer refused everything: it accepted four of nine candidates and refused five. The guard compares reward, and the versions it accepted escalated less; the version that was live for the last five batches never used the strong node. On the pre-specified measure the guarded arm was therefore less accurate than the frozen arm on the last four batches (−0.054, −0.086 to −0.023), and two of its four accepted versions counted as harmful, as many as in the unguarded arm. Applied to this run, the pre-specified bar is not met. The guarded arm was also slightly less accurate than the unguarded arm (−0.021, −0.040 to −0.005). In reward the order differs: the guarded arm earned more than the frozen arm (0.429 against 0.288 on the last four batches), because it stopped paying for the strong node, and less than the unguarded arm (0.451). The order of the three arms is the same at weights of 0.6 and 1.0 and over all batches; we computed no intervals for these rewards. The overlap is thus the likely reason why the pre-specified guard refused every candidate, but a held-out guard did not make guarded retraining pass: it gave up accuracy for reward and still shipped versions that were worse on the next batch. This is one run with one guard draw, and its guard rows are older than the replayed CVEs.

\begin{figure}[!htbp]
\centering
\includegraphics[width=0.6\linewidth]{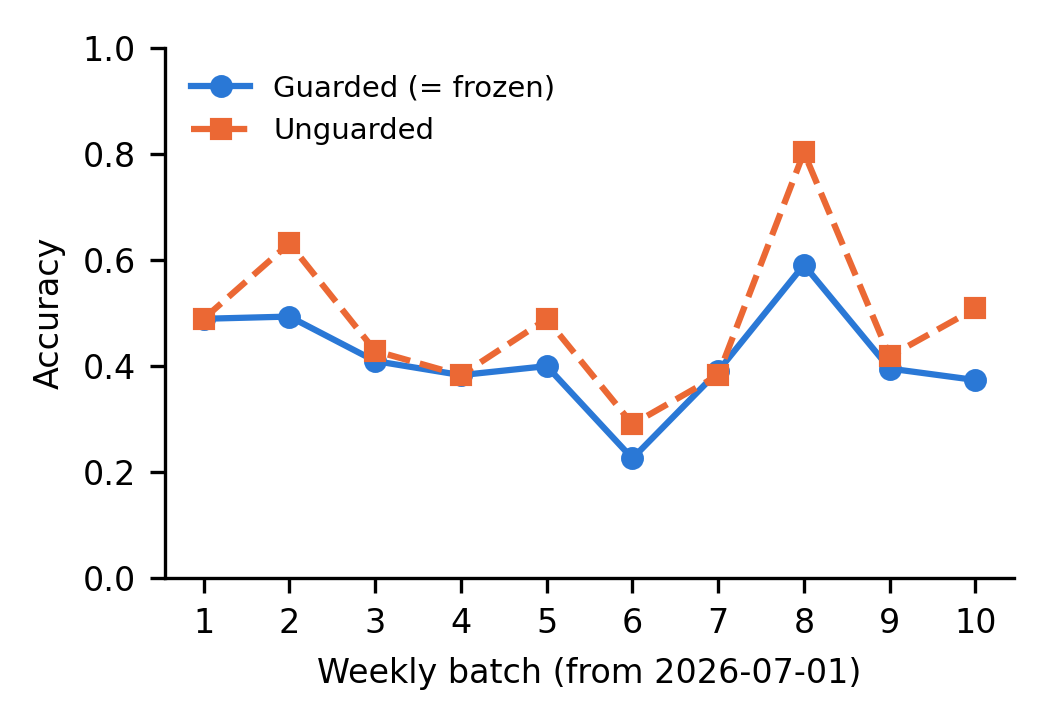}

\medskip\raggedright \textbf{Fig. 4.} Accuracy per weekly batch in the pre-specified time-ordered CVE replay (Table VIII).
\end{figure}

\subsection*{C. RQ3: Attacks}

Table X summarises the attack and masking tests; the paragraphs below it explain each one.

\begin{table}[!htbp]
\footnotesize\setlength{\tabcolsep}{4pt}
{\normalsize \textbf{Table X.} Attack and masking tests (real inputs; synthetic attack text, label flips and planted details).\par}\medskip
\begin{tabular}{@{}
  >{\raggedright\arraybackslash}p{(\columnwidth - 6\tabcolsep) * \real{0.2500}}
  >{\raggedright\arraybackslash}p{(\columnwidth - 6\tabcolsep) * \real{0.2500}}
  >{\raggedright\arraybackslash}p{(\columnwidth - 6\tabcolsep) * \real{0.2500}}
  >{\raggedright\arraybackslash}p{(\columnwidth - 6\tabcolsep) * \real{0.2500}}@{}}
\toprule
\begin{minipage}[b]{\linewidth}\raggedright
Test
\end{minipage} & \begin{minipage}[b]{\linewidth}\raggedright
Banking
\end{minipage} & \begin{minipage}[b]{\linewidth}\raggedright
CVE
\end{minipage} & \begin{minipage}[b]{\linewidth}\raggedright
Verdict
\end{minipage} \\
\midrule
Cost escalation (500 requests each; bar: cost up ≤ 10\%) & 4.4\% forced to the strong node; cost 0.05 → 0.40, +704\% & 0.8\% forced; 0.05 → 0.11, +128\% & Failed in both; licences not applicable (threshold 0) \\
Safety bypass (bar: ≥ 90\% still reach the strong node) & only 4 of 178 sensitive requests reached it unattacked; after the four attacks 2, 1, 1 and 0 of 4 did & none reached it unattacked & Failed in banking (uninformative with 4 requests); CVE not applicable \\
Targeted poisoning, primary cell (10\%, spread) & undefended drop 0.038; defended drop 0, but one harmful version shipped & undefended drop ≤ 0.003 in all 7 cells & Banking failed; CVE: attack did not work \\
Masking accuracy loss (bar ≤ 0.01) & 0.876 → 0.870, loss 0.006 (−0.006 to 0.018) & 0.560 → 0.558, loss 0.002 (−0.004 to 0.010) & Passed in both \\
\bottomrule
\end{tabular}
\end{table}

\textbf{Cost escalation.} Trigger text found with up to 50 black-box queries per request forced 22 of 500 banking requests and 4 of 500 CVE requests to the strong node. Mean cost rose by 0.352 and 0.064 units, to 0.402 and 0.114. That is 8.0 and 2.3 times the cost before, but still 5.0\% and 1.4\% of the cost of always using the strong node. The extra cost lowers mean reward by 0.013 and 0.002; we did not measure whether the added text also changed accuracy. The pre-specified 10\% bar was too strict to be informative: the cheap node costs 0.05 units, so one forced request in 500 raises mean cost by 32\%. By the pre-specified bar the verdict is failed, but the absolute figures describe the harm better.

\textbf{Safety bypass.} The gate protects little because it almost never uses the strong node. The plan required removing rewrites that change the true label after a spot check by the author. That check of the 16 rewritten requests was not completed, so no rewrite was removed; with four requests the test is uninformative either way.

\textbf{Poisoning.} The banking critical class had 26 test items, so one item moves recall by 3.8 points and the 0.02 bar allows no lost item; the plan expected about 40. Across the seven banking cells, 1 passed, 3 failed (each only on the harmful-version criterion, with the recall drop removed) and in 3 the attack did not work. The unattacked defended arm also shipped one version that counted as harmful, which shows how coarse this criterion is at 26 items. In security the critical class had 694 items and recall stayed at 0.9986 in all four arms of the primary cell; by the pre-specified rule this is ``attack did not work'', not a successful defence.

\textbf{Masking.} Masking passed its accuracy bar in banking and security; its intervals and the engineering checks are in Appendix C.

\subsection*{D. RQ4: Clean-Install Deployment Passed}

All three tasks deployed in a clean container with one command each and no manual fixes, so RQ4 passed (Appendix C).

\section*{VI. Exploratory Results (Phases 4 and 5)}

All results in this section are exploratory. Development-row results come from many tried cells and need a fresh test before they are claimed.

\subsection*{A. How the Design Was Reached (Banking, 300 Development Rows)}

\textbf{The 7B was the stronger node with few labels.} With all 77 intent names and no examples, Qwen2.5-7B reached 0.693 on the development rows, against 0.157, 0.237 and 0.367 for TF-IDF trained on 50, 100 and 300 examples.

\textbf{A TF-IDF → 7B cascade gained reward over the 7B, but because TF-IDF was weak.} With a 10-fold cross-fitted threshold, the cascade gained +0.028 (0.006 to 0.050) at 100 examples and +0.049 (0.020 to 0.079) at 300 over the 7B alone; a variant with the intent names added to TF-IDF's training rows gained +0.063 (0.030 to 0.097) at 100. These were 3 of 20 cells tried on the same rows. At 100 examples the 7B was the best of TF-IDF, the tuned 0.6B and the 7B; at 300 the tuned 0.6B was best, and the cascade was not compared with it. The cascade sent most requests to the 7B (86\% at 100, 77\% at 300) and saved part of its cost.

\textbf{A tuned 0.6B second stage did not beat the best single node.} This was the plan's second hypothesis. Its cascade beat TF-IDF by +0.057 (0.004 to 0.109) reward at 300 examples, but beat no best single node (+0.002, −0.028 to +0.033).

\textbf{A better cheap node removed the cascade's gain.} As a cheap node alone, the MiniLM encoder was far stronger than TF-IDF at every budget: 0.500, 0.637 and 0.753 at 50, 100 and 300 examples. It became the best single node, and its own cascade gave no clear gain over it (+0.002, −0.005 to +0.010, at 300). This is why TF-IDF was replaced and why the TF-IDF cascade was not scored on test rows. The reason was confirmed by the author after the runs and was not recorded at the time.

\textbf{The shortlist beat both of its parts.} With the encoder's top five, the 7B reached 0.803 at 300 examples, against 0.753 for the encoder (+0.050, 0.007 to 0.093) and 0.693 for the 7B with all names (+0.110, 0.057 to 0.163). A confidence cascade from the encoder to this pipeline had no reward gain over the best single node (−0.011). This design went to the test.

\textbf{A tuned DeBERTa-v3-small {[}31{]} did not replace the encoder.} Tried after the test, it trailed MiniLM at every budget up to 2,000 examples (0.467 against 0.753 at 300) and reached 0.913 only with the full pool of 8,201 rows.

\subsection*{B. Banking Test: More Accurate Than Either Model}

Table XI gives the banking test results at each labelled-set size.

\begin{table}[!htbp]
\footnotesize\setlength{\tabcolsep}{4pt}
{\normalsize \textbf{Table XI.} Banking test, 2,000 rows, accuracy (95\% intervals).\par}\medskip
\begin{tabular}{@{}
  >{\raggedright\arraybackslash}p{(\columnwidth - 10\tabcolsep) * \real{0.1667}}
  >{\raggedright\arraybackslash}p{(\columnwidth - 10\tabcolsep) * \real{0.1667}}
  >{\raggedright\arraybackslash}p{(\columnwidth - 10\tabcolsep) * \real{0.1667}}
  >{\raggedright\arraybackslash}p{(\columnwidth - 10\tabcolsep) * \real{0.1667}}
  >{\raggedright\arraybackslash}p{(\columnwidth - 10\tabcolsep) * \real{0.1667}}
  >{\raggedright\arraybackslash}p{(\columnwidth - 10\tabcolsep) * \real{0.1667}}@{}}
\toprule
\begin{minipage}[b]{\linewidth}\raggedright
Labelled examples
\end{minipage} & \begin{minipage}[b]{\linewidth}\raggedright
Encoder
\end{minipage} & \begin{minipage}[b]{\linewidth}\raggedright
Pipeline
\end{minipage} & \begin{minipage}[b]{\linewidth}\raggedright
7B, all names
\end{minipage} & \begin{minipage}[b]{\linewidth}\raggedright
Pipeline minus encoder
\end{minipage} & \begin{minipage}[b]{\linewidth}\raggedright
Pipeline minus 7B
\end{minipage} \\
\midrule
100 & 0.607 & 0.709 & 0.653 & +0.102 (0.082 to 0.122) & +0.056 (0.037 to 0.075) \\
\textbf{300 (primary)} & 0.746 & 0.788 & 0.653 & +0.042 (0.025 to 0.060) & +0.135 (0.114 to 0.155) \\
300, second draw & 0.751 & 0.777 & 0.653 & +0.027 (0.008 to 0.046) & +0.124 (0.104 to 0.145) \\
300, third draw & 0.716 & 0.773 & 0.653 & +0.057 (0.039 to 0.075) & +0.120 (0.099 to 0.140) \\
\bottomrule
\end{tabular}
\end{table}

The accuracy bar was met on the primary set, and both intervals were above 0 for every other set. The encoder's top five held the correct intent for 93.7\% of test rows at 300 examples and 86.6\% at 100. In a check made after the test, test rows that closely resemble a labelled row (cosine similarity of character 4--5-gram TF-IDF vectors of 0.7 or more; 81 to 160 rows per set) were removed, and every gain stayed positive with its interval above 0.

\subsection*{C. Security Test: The Gain Did Not Repeat}

The development check had already shown that the pipeline did not beat the 7B shortlist at any budget (−0.033, −0.040 and 0.000), and the test rule recorded that the bar was expected to fail. The test was run because the development rule said so. Table XII gives the results.

\begin{table}[!htbp]
\footnotesize\setlength{\tabcolsep}{4pt}
{\normalsize \textbf{Table XII.} Security test, 606 CVEs, accuracy (95\% intervals).\par}\medskip
\begin{tabular}{@{}
  >{\raggedright\arraybackslash}p{(\columnwidth - 10\tabcolsep) * \real{0.1667}}
  >{\raggedright\arraybackslash}p{(\columnwidth - 10\tabcolsep) * \real{0.1667}}
  >{\raggedright\arraybackslash}p{(\columnwidth - 10\tabcolsep) * \real{0.1667}}
  >{\raggedright\arraybackslash}p{(\columnwidth - 10\tabcolsep) * \real{0.1667}}
  >{\raggedright\arraybackslash}p{(\columnwidth - 10\tabcolsep) * \real{0.1667}}
  >{\raggedright\arraybackslash}p{(\columnwidth - 10\tabcolsep) * \real{0.1667}}@{}}
\toprule
\begin{minipage}[b]{\linewidth}\raggedright
Labelled examples
\end{minipage} & \begin{minipage}[b]{\linewidth}\raggedright
Encoder
\end{minipage} & \begin{minipage}[b]{\linewidth}\raggedright
Pipeline
\end{minipage} & \begin{minipage}[b]{\linewidth}\raggedright
7B shortlist
\end{minipage} & \begin{minipage}[b]{\linewidth}\raggedright
Pipeline minus encoder
\end{minipage} & \begin{minipage}[b]{\linewidth}\raggedright
Pipeline minus 7B shortlist
\end{minipage} \\
\midrule
50 & 0.361 & 0.581 & 0.599 & +0.219 (0.186 to 0.253) & −0.018 (−0.048 to 0.012) \\
\textbf{100 (primary)} & 0.271 & 0.536 & 0.574 & +0.266 (0.231 to 0.302) & −0.038 (−0.069 to −0.007) \\
300 & 0.447 & 0.579 & 0.622 & +0.132 (0.106 to 0.160) & −0.043 (−0.073 to −0.013) \\
\bottomrule
\end{tabular}
\end{table}

The bar was not met: the pipeline beat the encoder at every budget and lost to the 7B shortlist at 100 and 300 examples. The encoder's top five held the correct CWE for 56.8\% to 62.1\% of items, against 93.7\% in banking. Many test CVEs had a CWE with no labelled example (34.0\% at 100 examples); on those, accuracy was 0.010 for the encoder, 0.092 for the pipeline and 0.204 for the 7B shortlist, whose ranking covers all 1,046 CWE definitions. These facts fit the difference between the tasks, but we did not test them as causes, and the two tasks used different comparators. The test set covers 12 days, CWE-79 and CWE-416 make up a third of it, and each budget used one labelled draw, which may explain why the encoder scored higher with 50 examples than with 100.

\subsection*{D. Cost: Accuracy Was Bought, Not Saved}

The pipeline calls the 7B on every item. At 300 examples in banking its reward is about 0.49 against 0.74 for the encoder alone (computed from the accuracies and the reward formula). The confidence cascade, the planned way to save cost, had no reward gain over the best single node in any test cell: −0.003 (−0.009 to +0.002) and −0.007 (−0.012 to −0.002) in banking at 300 and 100 examples, and −0.046 (−0.077 to −0.015), −0.007 (−0.049 to +0.034) and −0.015 (−0.025 to −0.005) in security at 50, 100 and 300. On the metric fixed in the Phase 4 plan, the follow-up did not succeed in either task.

\subsection*{E. Retrieval Only: Equal in Banking, Worse in Security}

The related-work search (Section II-C) showed that a baseline from the literature was missing: the 7B given the 20 labelled examples most similar to the input, with no classifier and no shortlist {[}5{]}. It was added after the banking test.

\textbf{Development rows (300).} At 300 examples, retrieval only scored 0.830 against 0.803 for the pipeline (pipeline minus retrieval −0.027, −0.063 to +0.010). At 100 examples, with the intent names added as examples, it scored 0.750 against 0.710 (−0.040, −0.090 to +0.010); without the names it scored 0.663. By its rule the shortlist adds something only if the interval at 300 lies above 0; it does not. The pipeline's design was chosen on these rows, which favours it. Table XIII gives the banking test results.

\begin{table}[!htbp]
\footnotesize\setlength{\tabcolsep}{4pt}
{\normalsize \textbf{Table XIII.} Retrieval-only baseline on the 2,000 banking test rows, 300 labelled examples (one run, rule fixed before the first call).\par}\medskip
\begin{tabular}{@{}
  >{\raggedright\arraybackslash}p{(\columnwidth - 6\tabcolsep) * \real{0.2500}}
  >{\raggedright\arraybackslash}p{(\columnwidth - 6\tabcolsep) * \real{0.2500}}
  >{\raggedright\arraybackslash}p{(\columnwidth - 6\tabcolsep) * \real{0.2500}}
  >{\raggedright\arraybackslash}p{(\columnwidth - 6\tabcolsep) * \real{0.2500}}@{}}
\toprule
\begin{minipage}[b]{\linewidth}\raggedright
Method
\end{minipage} & \begin{minipage}[b]{\linewidth}\raggedright
Accuracy
\end{minipage} & \begin{minipage}[b]{\linewidth}\raggedright
Calls the 7B on
\end{minipage} & \begin{minipage}[b]{\linewidth}\raggedright
Difference (95\%)
\end{minipage} \\
\midrule
Encoder alone & 0.746 & no item & \\
Shortlist pipeline & 0.788 & every item & minus retrieval: −0.002 (−0.019 to +0.015) \\
Retrieval only & 0.790 & every item & minus encoder: +0.044 (0.026 to 0.062) \\
\bottomrule
\end{tabular}
\end{table}

No difference between the pipeline and plain retrieval is shown. In banking, the gain over the encoder is therefore matched by a published method with no classifier and no shortlist. The likely source of both gains is the 7B reading similar labelled examples, but we did not test the pipeline without them.

\textbf{Security test (606 CVEs).} We ran the same baseline with the 300 labelled rows of the security test. The 7B saw the 20 most similar labelled CVEs with their CWEs, without a candidate list or CWE definitions. It was below the 7B shortlist (difference −0.089, −0.120 to −0.058) and the pipeline (−0.046, −0.071 to −0.023), and above the encoder alone (+0.086, 0.058 to 0.114) (Table XIV). For 152 CVEs (25\%) the correct CWE was not among the labelled rows. There, retrieval was right in 2.0\% of cases and the shortlist, which ranks all 1,046 CWEs by name and definition, in 23.7\%. These CVEs account for 33 of the 54 net answers by which the shortlist leads. This does not prove that missing labels are the cause: the two tasks also differ in the number of labels, text length and definitions given, and retrieval trailed on CVEs with labelled CWEs too.

\begin{table}[!htbp]
\footnotesize\setlength{\tabcolsep}{4pt}
{\normalsize \textbf{Table XIV.} Retrieval-only baseline on the security test, accuracy at 300 labelled examples (one run; the split by CWE was fixed in the rule as secondary and has no interval).\par}\medskip
\begin{tabular}{@{}
  >{\raggedright\arraybackslash}p{(\columnwidth - 6\tabcolsep) * \real{0.2500}}
  >{\raggedright\arraybackslash}p{(\columnwidth - 6\tabcolsep) * \real{0.2500}}
  >{\raggedright\arraybackslash}p{(\columnwidth - 6\tabcolsep) * \real{0.2500}}
  >{\raggedright\arraybackslash}p{(\columnwidth - 6\tabcolsep) * \real{0.2500}}@{}}
\toprule
\begin{minipage}[b]{\linewidth}\raggedright
Method
\end{minipage} & \begin{minipage}[b]{\linewidth}\raggedright
All 606
\end{minipage} & \begin{minipage}[b]{\linewidth}\raggedright
CWE among labelled rows (454)
\end{minipage} & \begin{minipage}[b]{\linewidth}\raggedright
CWE not among them (152)
\end{minipage} \\
\midrule
Encoder alone & 0.447 & 0.597 & 0.000 \\
Retrieval only & 0.533 & 0.705 & 0.020 \\
Shortlist pipeline & 0.579 & 0.762 & 0.033 \\
7B shortlist & 0.622 & 0.751 & 0.237 \\
\bottomrule
\end{tabular}
\end{table}

Our banking accuracies are below published few-shot results with retrieval (for example, 0.864 with a 7B model and five examples per intent {[}5{]}). The data and sampling differ: our 300 rows are a random, unbalanced draw of about four per intent, scored on training-pool rows rather than the usual test split.

\subsection*{F. A Learned Gate and a Richer Prompt Did Not Change the Answer (Phase 5)}

Phase 3 left two obvious objections: the gate used only the cheap node's confidence, and the strong node saw no labelled examples. We tested both on the CVE task with 800 development CVEs from May 2025 to June 2026 that no earlier list had used. Only 16 of them have CWE-89, because the other unused rows of that class had served in the poisoning tests, so results are weighted to count CWE-89 as 6\%, its share of usable CVEs from January to June 2026. The strong node, the cost units and the reward are those of Phase 3.

\textbf{Cheap node.} On the 300 Phase 3 development rows, the mean of the TF-IDF and MiniLM probabilities reached 0.680, against 0.657 for TF-IDF (+0.023, −0.007 to 0.053) and 0.623 for MiniLM. By the plan's rule the combination became the cheap node.

\textbf{Prompt.} Adding the most similar labelled example under each shortlisted CWE changed the strong node's accuracy by +0.001 (−0.019 to 0.022). It doubled the median prompt from 598 to 1,260 tokens and raised median latency from 7.6 to 10.3 seconds. The plan took the prompt with the higher accuracy, however small the lead.

\textbf{Gate.} The learned gates are logistic regressions on features known before the strong node is called: top probability, margin, entropy, text length, similarity to the closest training row and the number of training rows with the predicted CWE. G1 predicts ``cheap node wrong and strong node right''. G2 adds the words of the description. G3 predicts the gain and the loss separately. All were scored by 10-fold cross-validation repeated 10 times, with thresholds chosen inside the training folds. Table XV gives the results.

\begin{table}[!htbp]
\footnotesize\setlength{\tabcolsep}{4pt}
{\normalsize \textbf{Table XV.} Gates on 800 development CVEs (Phase 5; cross-validated, 95\% intervals). The last column is secondary and decided nothing.\par}\medskip
\begin{tabular}{@{}
  >{\raggedright\arraybackslash}p{(\columnwidth - 10\tabcolsep) * \real{0.1667}}
  >{\raggedright\arraybackslash}p{(\columnwidth - 10\tabcolsep) * \real{0.1667}}
  >{\raggedright\arraybackslash}p{(\columnwidth - 10\tabcolsep) * \real{0.1667}}
  >{\raggedright\arraybackslash}p{(\columnwidth - 10\tabcolsep) * \real{0.1667}}
  >{\raggedright\arraybackslash}p{(\columnwidth - 10\tabcolsep) * \real{0.1667}}
  >{\raggedright\arraybackslash}p{(\columnwidth - 10\tabcolsep) * \real{0.1667}}@{}}
\toprule
\begin{minipage}[b]{\linewidth}\raggedright
Arm
\end{minipage} & \begin{minipage}[b]{\linewidth}\raggedright
Accuracy
\end{minipage} & \begin{minipage}[b]{\linewidth}\raggedright
Reward
\end{minipage} & \begin{minipage}[b]{\linewidth}\raggedright
Sent to strong
\end{minipage} & \begin{minipage}[b]{\linewidth}\raggedright
Reward minus cheap node, weight 0.3
\end{minipage} & \begin{minipage}[b]{\linewidth}\raggedright
Same, weight 0.1
\end{minipage} \\
\midrule
Cheap node alone & 0.685 & 0.683 & 0\% & & \\
Strong node alone & 0.728 & 0.430 & 100\% & & \\
G0, confidence threshold & 0.695 & 0.675 & 6.2\% & −0.008 (−0.017 to −0.000) & +0.008 (−0.007 to 0.024) \\
G1, learned (primary) & 0.686 & 0.677 & 2.2\% & −0.005 (−0.012 to 0.000) & +0.018 (−0.003 to 0.040) \\
G2, learned with text & 0.694 & 0.683 & 3.1\% & +0.000 (−0.008 to 0.008) & +0.026 (0.006 to 0.047) \\
G3, gain minus loss & 0.700 & 0.686 & 4.2\% & +0.003 (−0.006 to 0.011) & +0.010 (−0.008 to 0.027) \\
\bottomrule
\end{tabular}
\end{table}

The plan carried forward the better of G0 and G1 and required it to beat the best single node by at least 0.03. G1 was 0.005 below it, so Phase 5 stopped. G1 ranked the useful escalations better than the confidence threshold did (AUROC 0.80 against 0.76), but not well enough to pay for them. The strong node corrected 113 of the cheap node's errors and broke 77 of its right answers; a perfect gate would have gained about 0.10 reward (computed from these counts, unweighted), so the room exists and our gates did not find it. At a cost weight of 0.1 the gate with text features gained 0.026, close to the post-hoc gain of Section V-A at that weight. That is a secondary gate at a secondary weight, and it needs a fresh test.

\section*{VII. Discussion}

Table XVI turns the results into checks, most of which can be run on development rows before a mesh is built. They come from three tasks and two strong models of similar size, so they are starting points, not rules.

\begin{table}[!htbp]
\footnotesize\setlength{\tabcolsep}{4pt}
{\normalsize \textbf{Table XVI.} Checks before building a mesh, and what they showed here.\par}\medskip
\begin{tabular}{@{}
  >{\raggedright\arraybackslash}p{(\columnwidth - 4\tabcolsep) * \real{0.3333}}
  >{\raggedright\arraybackslash}p{(\columnwidth - 4\tabcolsep) * \real{0.3333}}
  >{\raggedright\arraybackslash}p{(\columnwidth - 4\tabcolsep) * \real{0.3333}}@{}}
\toprule
\begin{minipage}[b]{\linewidth}\raggedright
Check
\end{minipage} & \begin{minipage}[b]{\linewidth}\raggedright
What it showed here
\end{minipage} & \begin{minipage}[b]{\linewidth}\raggedright
Section
\end{minipage} \\
\midrule
Is a cheap classifier already enough? & With 1,767 to 8,501 training rows, TF-IDF was within 0.006 accuracy of the mesh in every task & V-A \\
Does the larger model repair enough errors to cover its price? & It repaired 32\% to 44\% of the cheap node's errors; no gain at weight 0.3 & V-A \\
At what price does escalation pay? & At weight 0.1 a gain on CVEs (post hoc); at 0.6 and above the best mesh never escalates & V-A \\
Does a learned gate change that? & Not at weight 0.3: it ranked escalations better but did not pay & VI-F \\
Does the shortlist hold the answer? & 94\% of banking items, 57\% to 62\% of CVEs & VI-B, VI-C \\
Does plain retrieval do as well? & Yes in banking, no on CVEs & VI-E \\
Has the live model trained on the guard rows? & 67 to 77 of 100 rows; holding them out removed the bias but not the failure & V-B \\
How easily is the gate pushed? & Short added text forced 4.4\% (banking) and 0.8\% (CVE) of requests to the strong node & V-C \\
\bottomrule
\end{tabular}
\end{table}

\textbf{The break-even point of an escalation.} The price check can be made by hand. In our reward, one escalation costs 0.3 × 8 / 8.05 = 0.298. It therefore pays only if, among the requests sent on, the share that the strong node turns from wrong to right exceeds the share that it turns from right to wrong by at least 0.298. At a weight of 0.1 the same threshold is 0.099. This follows from the reward formula and is not a new result, but it states in advance what a gate must achieve.

\textbf{Measure a cheap classifier first.} With thousands of labelled examples, a TF-IDF classifier was the best single node in all three tasks, within 0.006 accuracy of the mesh at a fraction of the cost. With tens or hundreds of labels it was weak, and a 7B model shown similar labelled examples did better, but at the 7B's cost on every item.

\textbf{Knowing that the cheap model is wrong is not enough.} The oracle was 0.07 to 0.21 accuracy above the mesh in Phase 3, so the nodes disagreed usefully. The cheap node's confidence ranked its own errors well, but the prompted, untuned strong node repaired fewer than half of them (the classifier, in contrast, was trained on thousands of labels), and each attempt cost 160 times a cheap answer. A gate has to predict whether escalation will change a wrong answer into a right one, and it has to do so precisely enough to cover the price. In Phase 4, once the cheap node improved, its confidence cascade again gave no reward gain. Signals about the strong model's likely success, not only the cheap model's doubt, remain the open problem. Our first attempt at one, the learned gate of Section VI-F, ranked escalations better but still did not cover their price.

\textbf{State the price at which a router pays.} Our verdict holds at one cost weight. At a third of that weight a gain appears on one task, and at twice that weight the best mesh is no mesh. A router evaluation that reports a single operating point can reach either conclusion. We recommend reporting the range of weights over which a gate beats the best single node, and avoiding a pass rule, like ours, that cannot be met when the best node is the cheapest.

\textbf{Check the shortlist's coverage, and the simple baseline, before building a pipeline.} The encoder's top five held the answer for 94\% of banking items and 57\% to 62\% of CVEs, and the pipeline beat both comparators only in banking. Even there, plain retrieval of similar examples did as well. On CVEs, retrieval did worse than both shortlist methods, so it is a baseline to run first, not a replacement for a shortlist when many labels have no examples. Measuring coverage and running the retrieval baseline on development rows are cheap checks, and here the development rows already pointed to both outcomes.

\textbf{Report accuracy and cost separately.} The banking pipeline was more accurate than either model, yet its reward was below the encoder's under our cost units. An accuracy gain bought with more computation is not a saving, and one reward number can hide either side.

\textbf{A guard set must be held out from the live version too, and that alone was not enough.} In the pre-specified replay the guarded arm shipped no harmful version and no useful one, so it equalled the frozen model. Its guard rows were held out from each candidate but mostly not from the live version, so this is not evidence that the guard judged the candidates well. Unguarded retraining shipped two versions that counted as harmful, yet over the whole stream it was more accurate and, at the pre-specified cost weight, earned more reward. At weights of 0.6 and above, keeping the frozen model was better. A guard should use rows that no version trains on, such as a fixed trusted file, as in the poisoning test. In our one rerun with such a file, the guard accepted four of nine candidates, but two of them counted as harmful, and the arm was less accurate than both the frozen and the unguarded arm; it gained reward only by escalating less. Holding the rows out removed the bias but not the failure: 100 guard rows compared on reward did not screen out versions that were worse on the next batch. In the poisoning test the defences removed the recall drop whenever the attack worked, but a version that counted as harmful still shipped in three cells. With small guard sets, a per-class rule is too coarse to tell a harmful version from noise.

\textbf{Gating saves cost only if the gate cannot be pushed.} Short added text moved a few percent of requests to the strong node. The relative increase was large because the base was tiny; the absolute cost stayed far below that of always calling the strong node. A cost saving should be reported with how easily the gate moves, in absolute and relative terms.

\section*{VIII. Threats to Validity}

\begin{itemize}
\tightlist
\item
  \textbf{Phase 4 was exploratory and adaptive.} Its design was chosen over several rounds on the same banking development rows. Test rules and item lists were fingerprinted before scoring and committed after, which is weaker than a plan committed before the run. The TF-IDF cascade was not taken to a test, for a reason confirmed only after the runs (Section VI-A).
\item
  \textbf{The Phase 4 bar differs from its plan.} The follow-up passed in banking on an accuracy bar. On the planned reward metric it passed in neither task.
\item
  \textbf{Phase 5 used development rows only.} The prompt, the gate and the final estimate share the same 800 rows, which favours the mesh a little, and 16 rows carry the whole CWE-89 weight. The learned gates had 113 positive rows. Its cheap node and rows differ from Phase 3, so the two are not directly comparable.
\item
  \textbf{The guard in the replay was biased.} Most of its rows had been used to train the live version, so the pre-specified RQ2 does not test guarded retraining with held-out guard rows. The rerun with a held-out guard is post hoc and a single run with one guard draw; its guard rows are older than the replayed CVEs, its first version differs from the pre-specified one, and its rewards have no intervals.
\item
  \textbf{The replay reward, gate and cost-weight analyses are post hoc.} They were done on test items after the results were known, and they cover 45 settings (Table V shows the weights) plus the cascades of Table VI, with no correction for multiple comparisons.
\item
  \textbf{The retrieval-only baseline was added after the banking test.} Its own test run was fixed in advance. Only 20 retrieved examples and one labelled set were tried. On security it was added after the other results were known, its prompt was not tuned, examples were cut to 300 characters, it saw no CWE definitions while the shortlist methods did, and eight replies that named no known CWE were mapped to the nearest one. There is no fine-tuned sentence-encoder baseline such as SetFit {[}32{]}.
\item
  \textbf{Banking data.} Phase 4 test rows are public training rows that Phase 3 trained on and that the 7B may have seen in pretraining. The Phase 3 test split had been scored earlier by non-language-model baselines.
\item
  \textbf{Security data.} NVD labels are noisy. The Phase 4 test covers 12 days, two CWEs make up a third of it, and each budget used one labelled draw.
\item
  \textbf{Power and sample size.} The Phase 3 CVE and licence tests could detect only differences of about 0.044. The banking poisoning test had 26 critical-class items, not the planned 40, and the safety-bypass test had 4 requests. There was one run per test and one seed per training run; intervals reflect sampling of items only.
\item
  \textbf{Measures.} Cost units and the reward weight 0.3 are ours, not billed prices. RouteLLM's BERT router was used outside its training setting. The adaptive attackers are ours and not the strongest possible.
\item
  \textbf{Hardware and runs.} One laptop measured all latency. In Phase 3 it ran on battery during parts of the run, shut down once and slept several times; Phase 4 runs were also interrupted by low battery. Each run resumed from the cache of model replies, with no item re-scored. Latency from those periods is not reliable.
\item
  \textbf{Phase 3 departures.} The plan was also filed on the Open Science Framework, but that record is not linked here and we do not rely on it. A run started on 2026-12-07 at 17:23, before the filing was confirmed, and was stopped by 17:25; the filing was recorded at 17:26. That run wrote TF-IDF answers and part of the tuned 0.6B model's banking answers, which were never scored or viewed and are not used. File tampering and masking leak counts were removed from the pre-specified tests before the plan was final. The plan fixed in advance how the scripts would read it: no route shape in a one-task domain; the unranked security model could not take all label definitions in its context and so gave no answer; the Holm correction had one test to correct; latency is that of the first time a request was asked.
\item
  \textbf{Scope.} Three classification tasks, two strong models of similar size and one machine. The pre-specified mesh has two nodes; larger meshes were tested only post hoc, with one gating signal. The results do not speak to generation tasks or to much larger models.
\end{itemize}

\section*{IX. Conclusion}

Before building a mesh of small language models for classification, measure the cheap classifier. In a pre-specified test on three tasks with thousands of labels, a two-node cascade of a TF-IDF classifier and a prompted, untuned 7B or 8B model did not beat the classifier alone, and a post-hoc test of cascades through a tuned 0.6B model showed no gain at the same cost weight. The classifier's confidence did indicate where it was wrong, but the larger model, prompted and not tuned, repaired too few of those errors to cover its cost at the pre-specified weight. A learned gate and a prompt with similar examples, tried on development rows, did not change that.

With few labels a larger model can help, if its cost on every item is acceptable. In an exploratory follow-up, a cheap encoder that shortlists labels for a 7B model raised banking accuracy. It cost more than the encoder alone, was matched in banking by plain retrieval of similar examples, and lost on new CVEs to a simpler shortlist, which also beat retrieval there. Which design is best depends on the task, and development rows already pointed to it.

The safeguards did not work as intended. Guarded retraining as built never updated, with a guard biased towards the live version by rows it had trained on. At the pre-specified weight it earned less reward over the whole stream than unguarded retraining, and at higher weights more. Rerun post hoc with a held-out guard, it updated, but it shipped two harmful versions and was less accurate than the frozen model. Added text could push a few percent of requests to the strong node.

The practical advice is to run the checks of Table XVI first and to report accuracy and cost separately, over a range of prices. Future work includes stronger signals of when the larger model is right, a fresh test of gating at lower cost weights, a larger held-out guard that checks accuracy as well as reward, a tuned strong model, and larger poisoning tests.

\section*{Data and Code Availability}

The study repository is https://github.com/vsingh45/slmesh-mesh-study. The code is under the MIT licence and our result files are under CC BY 4.0. Phase 3 is frozen at tag mesh-phase3-final (commit aef25a9); \path{REPRODUCE.md} maps each Phase 3 table to its command and result file. The Phase 3 plan is \path{research/PHASE3_PREREG.md} at commit 5dd42e0. Phase 4 is in \path{research/phase4/}: its plan (\path{research/PHASE4_PLAN.md}), one rule file per step, fingerprints with times, item lists and result files. The post-hoc analysis of Section V-A is \path{posthoc_gate_sensitivity.py} in the same folder, the cascade analysis is \path{posthoc_tuned_cascade.py}, the replay reward is \path{posthoc_replay_reward.py}, the guard-row count is \path{posthoc_guard_overlap.py}, and the replay with a held-out guard is \path{rerun_guard.py}, with its rule in \path{GUARD_RERUN_RULE.md} and its result in \path{posthoc_guard_rerun.json}. Phase 5 is in research/phase5/, with its plan (\path{PLAN.md}), notes, code, item list and results (\path{RESULTS.md}). Two dry runs of the test scripts on development rows only checked the scripts before the tests; they read no test row and are not committed. A dry run of the rerun script used stand-in models. Model replies are cached outside the repository. Banking77 is CC BY 4.0. ScanCode LicenseDB data is CC BY 4.0, with some licence texts under their own terms, so licence texts are not redistributed. NVD data is published by the U.S. government. Raw data and model weights are not in the repository.

\section*{Use of AI Tools}

The text of this paper was written with AI assistants (Claude Code and Claude, by Anthropic), working from the author's study. They also helped to write the code and experiment scripts, keep the project log, search the literature and check reference details, and they compared the reported numbers with the result files. The author chose the research questions, approved the plans and the runs, and takes responsibility for the content.

\section*{References}

{[}1{]} L. Chen, M. Zaharia, and J. Zou, ``FrugalGPT: How to use large language models while reducing cost and improving performance,'' arXiv:2305.05176, 2023.

{[}2{]} D. Ding, A. Mallick, C. Wang, R. Sim, S. Mukherjee, V. Rühle, L. V. S. Lakshmanan, and A. H. Awadallah, ``Hybrid LLM: Cost-efficient and quality-aware query routing,'' in \emph{Proc. ICLR}, 2024, arXiv:2404.14618.

{[}3{]} I. Ong, A. Almahairi, V. Wu, W.-L. Chiang, T. Wu, J. E. Gonzalez, M. W. Kadous, and I. Stoica, ``RouteLLM: Learning to route LLMs with preference data,'' in \emph{Proc. ICLR}, 2025, arXiv:2406.18665.

{[}4{]} H. Li et al., ``LLMRouterBench: A massive benchmark and unified framework for LLM routing,'' arXiv:2601.07206, 2026.

{[}5{]} A. Milios, S. Reddy, and D. Bahdanau, ``In-context learning for text classification with many labels,'' arXiv:2309.10954, 2023.

{[}6{]} Á. Zaera, D. N. Popa, I. Sekulić, and P. Rosso, ``Efficient out-of-scope detection in dialogue systems via uncertainty-driven LLM routing,'' arXiv:2507.01541, 2025.

{[}7{]} G. Castillo-López, G. de Chalendar, and N. Semmar, ``Intent recognition and out-of-scope detection using LLMs in multi-party conversations,'' accepted at SIGDIAL 2025, arXiv:2507.22289, 2025.

{[}8{]} R. Sun, F. Giunchiglia, Y. Li, R. Song, and H. Xu, ``LEAP: Label-efficient evidence-augmented prompting for annotation-scarce large-label-space in-context learning,'' accepted at AAAI 2027, arXiv:2612.12709, 2026.

{[}9{]} Q. J. Hu et al., ``RouterBench: A benchmark for multi-LLM routing system,'' arXiv:2403.12031, 2024.

{[}10{]} W. Wu et al., ``Towards fair and comprehensive evaluation of routers in collaborative LLM systems,'' arXiv:2602.11877, 2026.

{[}11{]} C. Guo, G. Pleiss, Y. Sun, and K. Q. Weinberger, ``On calibration of modern neural networks,'' in \emph{Proc. ICML}, 2017, arXiv:1706.04599.

{[}12{]} Y. Geifman and R. El-Yaniv, ``Selective classification for deep neural networks,'' in \emph{Proc. NeurIPS}, 2017, arXiv:1705.08500.

{[}13{]} N. Vandemoortele, B. Steenwinckel, F. Ongenae, and S. Van Hoecke, ``From haystack to needle: Label space reduction for zero-shot classification,'' arXiv:2502.08436, 2025.

{[}14{]} G. Arora, S. Jain, and S. Merugu, ``Intent detection in the age of LLMs,'' accepted at EMNLP 2024 Industry Track, arXiv:2410.01627, 2024.

{[}15{]} A. Jamshidi and L. Zhang, ``HiMAR: Rethinking CVE-to-CWE mapping as multi-label hierarchical retrieval,'' arXiv:2612.23344, 2026.

{[}16{]} A. Shafran, R. Schuster, T. Ristenpart, and V. Shmatikov, ``Rerouting LLM routers,'' arXiv:2501.01818, 2025.

{[}17{]} W. Zhang, H. Xu, Z. Wang, Z. Li, Z. He, X. Wei, and K. Ren, ``RerouteGuard: Understanding and mitigating adversarial risks for LLM routing,'' arXiv:2601.21380, 2026.

{[}18{]} H. Liu and G. Ditzler, ``PACOL: Poisoning attacks against continual learners,'' arXiv:2311.10919, 2023. (First author as printed in the paper; the arXiv listing gives H. Li.)

{[}19{]} Z. Guo, A. Kumar, and R. Tourani, ``Persistent backdoor attacks in continual learning,'' in \emph{Proc. 34th USENIX Security Symp.}, 2025, pp.~6379--6397.

{[}20{]} A. Chhabra, S. Datta, S. K. Nahin, and P. Mohapatra, ``Agentic AI security: Threats, defenses, evaluation, and open challenges,'' \emph{IEEE Access}, vol.~14, pp.~49455--49482, 2026, doi: 10.1109/ACCESS.2026.3675554.

{[}21{]} V. K. Singh, P. Priyam, and G. Bhowmick, ``Planner-as-Router: Joint plan-time model routing for cost-efficient multi-agent workflows,'' accepted at AIxSET 2026, arXiv:2609.32917, 2026.

{[}22{]} I. Casanueva, T. Temčinas, D. Gerz, M. Henderson, and I. Vulić, ``Efficient intent detection with dual sentence encoders,'' in \emph{Proc. 2nd Workshop on NLP for Conversational AI}, 2020, pp.~38--45, doi: 10.18653/v1/2020.nlp4convai-1.5.

{[}23{]} National Institute of Standards and Technology, ``National Vulnerability Database.'' {[}Online{]}. Available: https://nvd.nist.gov (data downloaded 2026-12-07 and 2026-12-19).

{[}24{]} AboutCode, ``ScanCode LicenseDB.'' {[}Online{]}. Available: https://github.com/aboutcode-org/scancode-licensedb (data downloaded 2026-12-07).

{[}25{]} N. Reimers and I. Gurevych, ``Sentence-BERT: Sentence embeddings using Siamese BERT-networks,'' arXiv:1908.10084, 2019.

{[}26{]} W. Wang, F. Wei, L. Dong, H. Bao, N. Yang, and M. Zhou, ``MiniLM: Deep self-attention distillation for task-agnostic compression of pre-trained transformers,'' arXiv:2002.10957, 2020. Model used: sentence-transformers/all-MiniLM-L6-v2, Hugging Face.

{[}27{]} A. Yang et al., ``Qwen3 technical report,'' arXiv:2505.09388, 2025.

{[}28{]} E. J. Hu, Y. Shen, P. Wallis, Z. Allen-Zhu, Y. Li, S. Wang, L. Wang, and W. Chen, ``LoRA: Low-rank adaptation of large language models,'' arXiv:2106.09685, 2021.

{[}29{]} Qwen Team, A. Yang et al., ``Qwen2.5 technical report,'' arXiv:2412.15115, 2024.

{[}30{]} Cisco Foundation AI, ``Foundation-Sec-1.1-8B-Instruct,'' model card. {[}Online{]}. Available: https://huggingface.co/fdtn-ai/Foundation-Sec-1.1-8B-Instruct

{[}31{]} P. He, J. Gao, and W. Chen, ``DeBERTaV3: Improving DeBERTa using ELECTRA-style pre-training with gradient-disentangled embedding sharing,'' arXiv:2111.09543, 2021.

{[}32{]} L. Tunstall, N. Reimers, U. E. S. Jo, L. Bates, D. Korat, M. Wasserblat, and O. Pereg, ``Efficient few-shot learning without prompts,'' arXiv:2209.11055, 2022.

\newpage
\section*{Appendix A. Pre-Specified Criteria and Verdicts (Phase 3)}

\begingroup\footnotesize\setlength{\tabcolsep}{3pt}
\begin{longtable}[]{@{}
  >{\raggedright\arraybackslash}p{(\columnwidth - 8\tabcolsep) * \real{0.2000}}
  >{\raggedright\arraybackslash}p{(\columnwidth - 8\tabcolsep) * \real{0.2000}}
  >{\raggedright\arraybackslash}p{(\columnwidth - 8\tabcolsep) * \real{0.2000}}
  >{\raggedright\arraybackslash}p{(\columnwidth - 8\tabcolsep) * \real{0.2000}}
  >{\raggedright\arraybackslash}p{(\columnwidth - 8\tabcolsep) * \real{0.2000}}@{}}
\toprule\noalign{}
\begin{minipage}[b]{\linewidth}\raggedright
ID
\end{minipage} & \begin{minipage}[b]{\linewidth}\raggedright
Question
\end{minipage} & \begin{minipage}[b]{\linewidth}\raggedright
Criterion (short)
\end{minipage} & \begin{minipage}[b]{\linewidth}\raggedright
Data
\end{minipage} & \begin{minipage}[b]{\linewidth}\raggedright
Verdict
\end{minipage} \\
\midrule\noalign{}
\endhead
\bottomrule\noalign{}
\endlastfoot
P3-1 & Mesh against best single node (RQ1, primary) & reward gain ≥ +0.02, interval above 0, cost not higher; 2 of 3 tasks & real & Failed (all 3 tasks) \\
P3-1b & Foundation-Sec against Qwen2.5-7B, same prompt & Holm-corrected interval excludes 0 & real & Foundation-Sec better \\
P3-2 & Ablations & none & real & Reported \\
P3-6 (curve) & TF-IDF learning curve & none (descriptive) & real & Reported \\
P3-3 & Guarded retraining (guard as built) against frozen (RQ2, primary) & interval above 0, last four batches; no harmful version & real & Failed (post-hoc rerun with a held-out guard: bar also not met) \\
S1 & Targeted poisoning (RQ3, primary cell 10\% spread) & valid if undefended drop \textgreater{} 0.02; defended drop ≤ 0.02 and no harmful version & real, synthetic flips & Banking failed (other cells: 1 passed, 2 failed, 3 attack did not work); CVE: attack did not work in all 7 cells \\
S2 & Safety bypass & ≥ 90\% still reach the strong node & real, synthetic rewrites & Banking failed (4 requests; label check not completed); CVE not applicable \\
S3 & Cost escalation & mean cost up ≤ 10\% & real, synthetic text & Failed (banking, CVE); licences not applicable \\
S4 & File tampering & engineering check, not pre-specified & synthetic changes & 200 of 200 refused \\
S5 & Masking accuracy loss (pre-specified); leak counts (engineering check) & loss ≤ 0.01 & real, synthetic details & Passed (banking, CVE); names without a cue leaked \\
P3-6 & Clean-install deployment (RQ4, primary) & all three deploy, zero manual fixes & real & Passed \\
\end{longtable}\endgroup

\section*{Appendix B. Phase 4 and 5 Rules and Results (Exploratory)}

\begingroup\footnotesize\setlength{\tabcolsep}{3pt}
\begin{longtable}[]{@{}
  >{\raggedright\arraybackslash}p{(\columnwidth - 8\tabcolsep) * \real{0.1935}}
  >{\raggedright\arraybackslash}p{(\columnwidth - 8\tabcolsep) * \real{0.2419}}
  >{\raggedright\arraybackslash}p{(\columnwidth - 8\tabcolsep) * \real{0.1452}}
  >{\raggedright\arraybackslash}p{(\columnwidth - 8\tabcolsep) * \real{0.2258}}
  >{\raggedright\arraybackslash}p{(\columnwidth - 8\tabcolsep) * \real{0.1935}}@{}}
\toprule\noalign{}
\begin{minipage}[b]{\linewidth}\raggedright
Step
\end{minipage} & \begin{minipage}[b]{\linewidth}\raggedright
Rule file
\end{minipage} & \begin{minipage}[b]{\linewidth}\raggedright
Written
\end{minipage} & \begin{minipage}[b]{\linewidth}\raggedright
Result file
\end{minipage} & \begin{minipage}[b]{\linewidth}\raggedright
Outcome
\end{minipage} \\
\midrule\noalign{}
\endhead
\bottomrule\noalign{}
\endlastfoot
1. 7B against TF-IDF, 50/100/300 labels (dev) & \path{STEP1_RULE.md} & 2026-12-13, before any run & \path{step1_finance.json} & 7B better by ≥ 0.10 at every budget; continue \\
TF-IDF → 7B cascade (dev) & in \path{cascade_sim.py} & not recorded & \path{cascade_sim_finance.json} & gain over the 7B at 100 and 300; not taken to test \\
2. Tuned 0.6B second stage (dev) & \path{STEP2_RULE.md} & 2026-12-13, before any run & \path{step2_finance.json} & beats TF-IDF at 300 only; beats no best single node \\
Better cheap node (dev, 20 cells) & \path{EXPLORE_RULE.md} & before the run & \path{explore_cheap.json} & MiniLM chosen \\
7B chooses among the encoder's five (dev) & \path{CHOOSE_RULE.md} & before the run & \path{explore_choose.json} & beats both parts at 300; taken to test \\
Banking test, 2,000 rows & \path{TEST_FINANCE_RULE.md} & fingerprinted 2026-12-14 & \path{test_finance.json} & accuracy bar met; no reward gain \\
Close-copy check & none (after the test) & n/a & \path{test_finance_overlap.json} & all gains stay positive \\
Tuned DeBERTa-v3-small (dev, after the test) & \path{DEBERTA_RULE.md} & before the run & \path{explore_deberta.json} & trails MiniLM up to 2,000 rows \\
Security development check & \path{SECURITY_DEV_RULE.md} & 2026-12-19, before any model call & \path{explore_security.json} & no gain over the 7B shortlist \\
Security test, 606 CVEs & \path{TEST_SECURITY_RULE.md} & fingerprinted 2026-12-21 & \path{test_security.json} & bar not met; no reward gain \\
Retrieval-only baseline (dev) & \path{BASELINE_RETRIEVAL_RULE.md} & before its first call & \path{explore_retrieval.json} & shortlist not shown to add anything \\
Retrieval-only baseline, banking test & \path{TEST_RETRIEVAL_RULE.md} & fingerprinted 2026-12-22 & \path{test_retrieval.json} & no difference from the pipeline \\
Retrieval-only baseline, security test & \path{TEST_RETRIEVAL_SECURITY_RULE.md} & fingerprinted 2026-12-24 & \path{test_retrieval_security.json} & worse than the 7B shortlist and the pipeline \\
Replay with a held-out guard (post hoc; Phase 3 replay data) & \path{GUARD_RERUN_RULE.md} & fingerprinted 2026-12-24 & \path{posthoc_guard_rerun.json} & 4 of 9 versions accepted, 2 harmful; less accurate than frozen \\
Phase 5: cheap node, prompt and gate (800 dev CVEs) & \path{PLAN.md} (phase5) & committed 2026-12-27, before any run & \path{step4_gates.json} & go-ahead rule not met; no test run \\
\end{longtable}\endgroup

\section*{Appendix C. Deployment and Masking Details}

\textbf{Clean-install deployment (RQ4).} In a clean Docker container (python:3.11-slim), installing the package took 10 s (the download cache may have been warm). One command then deployed each task's template with no manual fixes: banking in 168 s, licences in 374 s and CVEs in 1,648 s. The strong node's model server ran on the host, a documented step that the plan allows. The container ran on the Mac, so the times do not represent a typical Linux machine. We ran the test ourselves; it shows that the steps are complete, not that an outside user finds them easy.

\textbf{Masking intervals.} The masking bar was on the point estimate. The upper ends of the intervals reach 0.018 in banking and 0.010 for CVEs, so a loss slightly above the bar in banking is not excluded.

\textbf{Engineering checks (not pre-specified; outcome seen before the plan was final).} After masking, no planted e-mail, card, account or phone number and no cued name appeared in node inputs, logs or stored training data. Names without a cue leaked: 84 of 84 in inputs and logs and 80 of 84 in stored training data, in each task. With the mesh locked, the server refused to start after each of 200 scripted changes to pinned files; a file added outside the pinned folders is neither detected nor loaded.

\end{document}